\documentclass{article}
\usepackage[T1]{fontenc}
\usepackage{microtype,graphicx,booktabs}
\usepackage[hyperfootnotes=false]{hyperref}

\usepackage[preprint]{icml2027}
\hypersetup{pdfsubject={Preprint on compressed omnidirectional super-resolution}}
\makeatletter
\gdef\icmlcorrespondingauthor@text{\textsuperscript{*}Guo Wang}
\renewcommand{\ICML@preprint}{\textit{Preprint.}}
\makeatother
\usepackage{float}
\usepackage{xurl} 
\usepackage{amsmath,amssymb,amsthm}

\usepackage{multirow,array,xspace,stfloats,dashrule,xcolor}
\ifdefined\fpeval\else\usepackage{xfp}\fi
\newcommand{\dcrtablerows}{\edef\arraystretch{\fpeval{1.045*\arraystretch}}}
\AddToHook{env/tabular/begin}{\dcrtablerows}
\AddToHook{env/tabular*/begin}{\dcrtablerows}
\definecolor{dcrshade}{HTML}{DFF1FA}
\makeatletter
\newcommand{\dcrrow}{\noalign{%
  \color{dcrshade}%
  \hrule height\dimexpr\ht\@arstrutbox+\dp\@arstrutbox\relax
  \kern-\dimexpr\ht\@arstrutbox+\dp\@arstrutbox\relax}}
\makeatother

\DeclareMathOperator{\clip}{clip}

\icmltitlerunning{DCR-360: Geometry-Aware and Transferable Correction for Omnidirectional SR}
\begin{document}
\twocolumn[
\icmltitle{DCR-360: Geometry-Aware and Transferable Correction\texorpdfstring{\\}{ }%
for Compressed Omnidirectional Super-Resolution}

\icmlsetsymbol{equal}{\ensuremath{\dagger}}
\icmlsetsymbol{corr}{*}
\begin{icmlauthorlist}
\icmlauthor{Jintong Hu}{insta,equal}\quad
\icmlauthor{Zhenyu Hu}{insta,equal}\quad
\icmlauthor{Jiayue Liu}{pku}\quad
\icmlauthor{Xiaoyue Wang}{insta}\quad
\icmlauthor{Guo Wang}{insta,corr}
\end{icmlauthorlist}
\icmlaffiliation{insta}{Insta360 Research\enspace}
\icmlaffiliation{pku}{Peking University}
\icmlkeywords{Omnidirectional super-resolution, RGB correction, spherical matching, model transfer}
\vskip 0.3in
]
\printAffiliationsAndNotice{\textsuperscript{\ensuremath{\dagger}}Equal contribution.\enspace}

\begin{abstract}
Panoramic images and videos have two distinctive geometric properties under equirectangular projection (ERP). Horizontal periodicity connects the left and right image boundaries, while latitude-dependent distortion changes the apparent shape of local structures. Together, these properties make fine details difficult to match and recover. How can we exploit this geometry while preserving the reconstruction ability of existing super-resolution (SR) models? We introduce \mbox{DCR-360}, a lightweight, plug-and-play adapter for compressed omnidirectional SR. Given a model's RGB prediction and three decoded frames, DCR-360 uses periodic ERP to match details across the seam and local tangent views to reduce distortion. It retains both matches and samples two additional points along the shorter wrapped path between them. A shared network compares the resulting observations with the RGB prediction to estimate a correction specific to that output. The adapter requires no access to the model's internal features or weights. With fewer than 0.15M additional trainable parameters, DCR-360 improves Y-PSNR by 0.221--0.376~dB across all 48 image SR settings on ODVista20 and OpenSAL100. At each compression level, the adapter trained on SwinIR transfers to four video SR models without retraining, yielding gains of 0.221--0.334~dB on short temporal windows.
\end{abstract}
\section{Introduction}\label{sec:intro}
Panoramic cameras and immersive displays let viewers look around a scene in any direction. A panorama, however, must distribute a limited budget of pixels and bits over the entire sphere. Even a high-resolution panorama may therefore show little detail in the small region a viewer chooses to inspect. Compression during storage and transmission further erodes fine textures and edges. Recovering these details from low-resolution, compressed panoramas is a central problem in image and video super-resolution (SR)~\cite{ntire360,odvista,odvista_challenge}.

\begin{figure}[t]
\centering
\includegraphics[width=.95\linewidth]{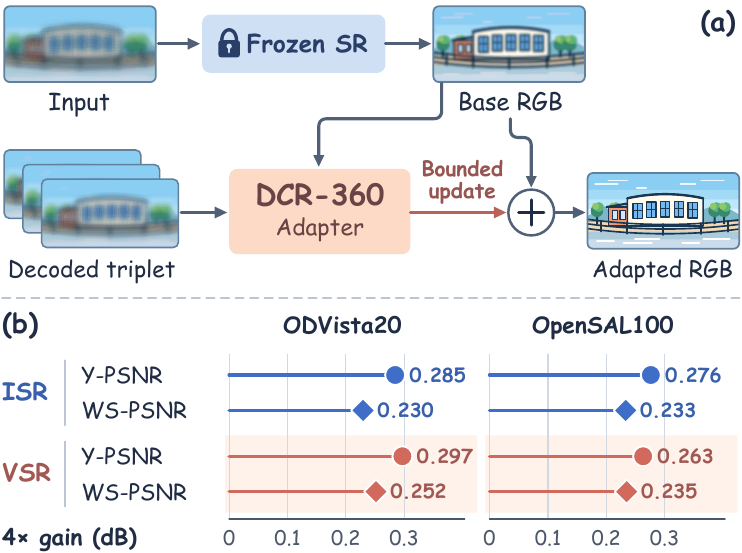}
\caption{\textbf{DCR-360.} (a) We refine frozen RGB outputs using three decoded frames. (b) Mean $\times4$ gains over four models and three quantization parameters (QPs). VSR reuses the SwinIR adapter.}
\label{fig:teaser}
\end{figure}

\begin{figure*}[!t]
\centering
\includegraphics[width=.995\textwidth]{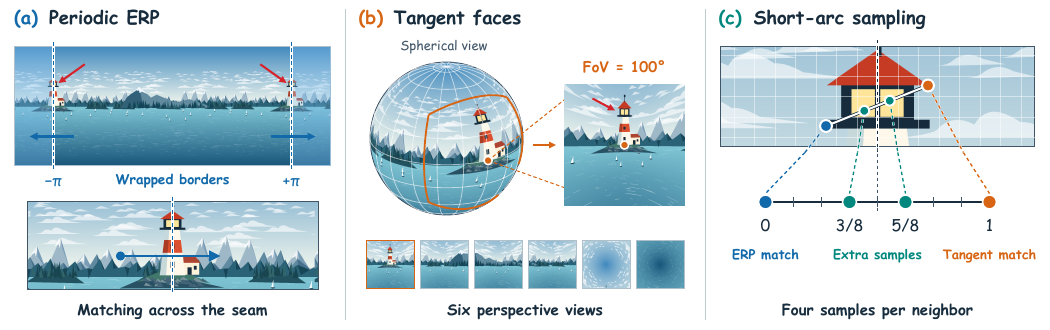}
\caption{\textbf{Motivation for dual-projection temporal alignment.} (a) Horizontal wrapping reconnects the two halves of the lighthouse across the ERP seam. (b) Six perspective views reduce local distortion near the poles and provide a second match. (c) For each neighbor, we sample both matches and two points at $3/8$ and $5/8$ along the shorter wrapped path between them.}
\label{fig:geometry}
\end{figure*}

Image SR (ISR) methods recover detail through deep features~\cite{edsr,rcan,swinir,hat}, continuous spatial representations~\cite{spheresr}, or semantic and gradient cues~\cite{shiscene}. Video SR (VSR) methods also draw on complementary observations across frames to resolve textures that are ambiguous in a single image~\cite{edvr,basicvsr,basicvsrpp,rvrt}. Both approaches rely on spatial relationships that change when a sphere is mapped onto a plane.

Equirectangular projection (ERP) unfolds the sphere onto a plane. Longitude is periodic, so the left and right image boundaries meet on the sphere. An object crossing this seam appears in two pieces at opposite ends of the image. Distortion also varies with latitude. The same object stretches horizontally as it approaches either pole~\cite{launet,spheresr,osrt}. Together, these properties change where a model should look for a detail and what that detail looks like.

Panoramic SR methods exploit this geometry through latitude-adaptive upsampling~\cite{launet}, distortion-aware feature extraction~\cite{osrt}, or fusion across projections~\cite{bposr}. Incorporating these designs into a trained model often requires architectural changes or retraining. Given the reconstruction quality of existing ISR and VSR models, \textbf{can we use panoramic geometry to refine their predictions while leaving the models intact?}

Consider a railing with closely spaced bars. Downsampling and compression can obscure the gaps. An SR model may recover the overall structure yet misplace an edge or underestimate its contrast. Slight motion shifts the bars to different subpixel positions across frames~\cite{irani1991}. The resulting observations can reveal where the reconstructed edges still need correction.

We propose \textbf{DCR-360}, a lightweight, plug-and-play adapter for compressed panoramic SR. Given the RGB prediction and three decoded low-resolution frames, it estimates a residual correction (Fig.~\ref{fig:teaser}). This interface works with both image and video models without accessing their internal features or updating their weights.

\emph{How can we locate the same detail reliably on the sphere?} Horizontal wrapping reconnects structures across the ERP seam (Fig.~\ref{fig:geometry}(a)), but leaves latitude-dependent distortion intact. Local tangent views reduce this distortion and provide a second match in perspective coordinates (Fig.~\ref{fig:geometry}(b)). The two matches can disagree near moving edges. Averaging their locations will discard both observations. We retain both matches and sample two points along the shorter wrapped path between them (Fig.~\ref{fig:geometry}(c)). This gives the adapter four observations per neighbor to compare with the same detail in the SR output.

Different models see the same decoded frames but may place a railing edge on opposite sides of its true position. They can share the geometric observations, yet need corrections in opposite directions. DCR-360 therefore compares the shared observations with each RGB prediction. This allows the same network to tailor the direction and magnitude of the correction to each model's prediction.

\textbf{Can a correction learned on an image model transfer to video models that already use neighboring frames?} On ODVista20 and OpenSAL100, DCR-360 improves Y-PSNR by 0.221--0.376~dB across 48 ISR settings. At each QP, the $\times4$ SwinIR adapter transfers to four VSR models without retraining, gaining 0.221--0.334~dB on short windows. At QP42, the transferred Full head improves WS-PSNR over both Center and ERP on all four video models \mbox{across both datasets.}

Our contributions are threefold.
\begin{itemize}
\setlength{\itemsep}{1pt}\setlength{\parskip}{0pt}
\item We introduce a plug-and-play adapter that refines image and video SR predictions through a shared RGB interface. It adds fewer than 0.15M trainable parameters and leaves the backbone unchanged.
\item We combine periodic ERP matching and local tangent views with short-arc sampling. We isolate the effect of horizontal wrapping by shifting the same detail from the image center to the seam.
\item We transfer one SwinIR adapter per QP to four video SR models without retraining. At QP42, we compare transfer with refitting the adapter on each video model.
\end{itemize}

\section{Related Work}
\paragraph{Super-resolution and compressed video.}
Image SR has progressed from convolutional mappings~\cite{srcnn,vdsr} to residual and dense networks~\cite{edsr,rdn}, channel attention~\cite{rcan,san} and windowed Transformers~\cite{swin,swinir,hat,srformer}. Video models combine frames through dynamic filters~\cite{duf}, deformable alignment~\cite{dcn,dcnv2,edvr}, recurrent propagation~\cite{frvsr,basicvsr,basicvsrpp} or temporal attention~\cite{vrt,rvrt}. Compression makes neighboring frames uneven in quality~\cite{mfqe,mfqev2}. Enhancement methods exploit temporal alignment~\cite{stdf,rfda}, coding priors~\cite{cpga} or multi-frame lookup tables~\cite{mfdlut}. We compare the final RGB prediction with aligned decoded frames to estimate a correction for each pixel in the SR output.

\paragraph{Omnidirectional reconstruction.}
Spherical sampling~\cite{spherenet,spheresr} and tangent images~\cite{tangentimages} address projection distortion. In ERP, LAU-Net adapts upsampling to latitude~\cite{launet} and OSRT adapts attention and convolution~\cite{osrt}. BPOSR fuses ERP and cubemap features~\cite{bposr}, while OmniSSR restores perspective views with a diffusion prior~\cite{omnissr}. For video, STDAN incorporates distortion into temporal alignment~\cite{an2026spatio}. Optical flow can use pyramidal warping~\cite{pwcnet} or global matching~\cite{gmflow}. Panoramic flow methods exploit tangent views~\cite{flow360} and multiple projections~\cite{mpflow}. DCR-360 retains both matches and samples between them to check the details of an existing reconstruction.

\paragraph{Adapting a frozen predictor.}
Self-supervised fine-tuning, adapters, prompts and low-rank updates operate inside the predictor~\cite{hu2026lota,houlsby,adaptformer,vpt,lora}. Panoramic imaging modules can modulate features using optical priors~\cite{jiangpfm}, and codec-aware enhancement can precede SR~\cite{pnpvcve}. DCR-360 operates after SR using decoded frames and the final RGB output. We test whether its learned mapping transfers to unseen predictors. Our evaluation measures distortion. Better reconstruction scores need not imply better perceptual quality~\cite{perceptiondistortion,lpips}.

\section{Method}
\label{sec:method}
\begin{figure*}[t]
\centering\includegraphics[width=.995\textwidth]{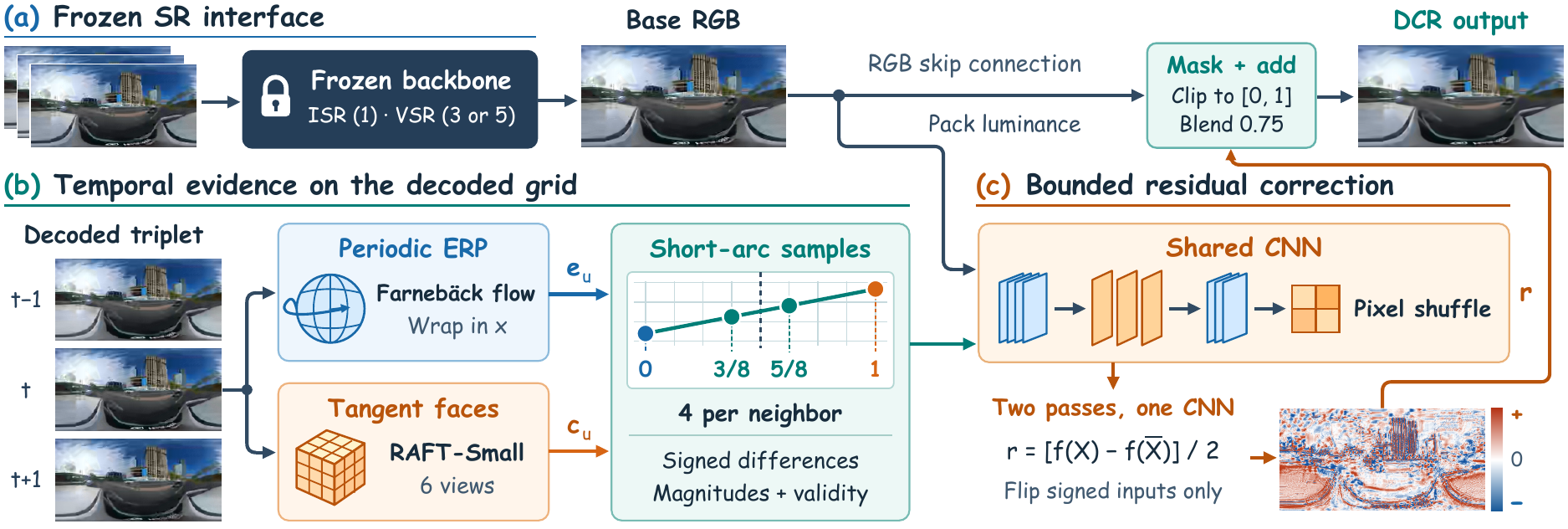}
\caption{\textbf{DCR-360 at inference.} (a) The frozen predictor reads one frame or a video window. (b) DCR samples the wrapped grid between the ERP and tangent matches for each neighbor. Dashes mark the seam. (c) One network processes the observations, packed prediction, center contrast and latitude twice, reversing only signed inputs on the second pass. For SwinIR at $\times4$, QP42, red and blue show positive and negative $r$ before masking (display range $\pm0.03$). Pixels without two valid ERP matches retain the frozen prediction.}
\label{fig:overview}
\end{figure*}

We evaluate both ERP and Full for transfer (Table~\ref{tab:transfer}). The decoded frames are shared across predictors. Each RGB output reveals a different estimate of the same details. Full adds a second match in tangent views (Fig.~\ref{fig:overview}).

\subsection{Frozen SR Interface}

Let $I_{t-1},I_t,I_{t+1}$ be decoded low-resolution RGB frames and $s\in\{2,4\}$ the scale factor.
The frozen output $B_t$ is the image prediction or the center prediction of a video model,
\begin{equation}
B_t=\begin{cases}
\mathcal F_s(I_t), &\text{ISR},\\
[\mathcal V_s(I_{t-r:t+r})]_t, &\text{VSR}.
\end{cases}
\end{equation}
The VSR radius is $r\geq 1$. For ISR, we select a head by backbone, scale and QP. For VSR, we reuse the corresponding SwinIR head. Its inputs are $B_t$ and the central decoded triplet. A video model may consume a longer window. The correction itself stays within that window. All backbones can share the same correspondence fields for a given triplet.

\subsection{Alignment on the sphere}

Let $H\times W$ denote the output grid and $h\times w$ the decoded grid, with $H=sh$ and $W=sw$. The center of a pixel $(x,y)$ has longitude and latitude
\begin{equation}
 \lambda=2\pi\left(\frac{x+1/2}{W}-\frac12\right),\quad
 \phi=\pi\left(\frac12-\frac{y+1/2}{H}\right).
\end{equation}
As Fig.~\ref{fig:geometry}(a) illustrates, the two ERP boundaries meet at the same meridian. We therefore wrap horizontal coordinates modulo the image width. A northward trajectory crossing the pole does not enter the image at its southern edge. The network replicates the outer rows at vertical boundaries. Local perspective views provide an alternative chart for matching near the poles.

For each neighbor $u\in\{t-1,t+1\}$, the periodic branch estimates Farneb\"ack flow on the horizontally extended decoded ERP~\cite{farneback}. The tangent branch uses frozen RAFT-Small~\cite{raft} with twelve updates on $384\times384$ perspective faces with $100^\circ$ fields of view~\cite{tangentimages} (Fig.~\ref{fig:geometry}(b)). Source positions from the two estimators are represented on the common output grid, with a validity indicator for each correspondence. Branch comparisons therefore reflect both the projection and \mbox{the flow estimator.}

\paragraph{Moving from coordinates to offsets.}
Averaging coordinates across the seam can place the result near the panorama center. We first subtract the target coordinate, then wrap the resulting horizontal offset~as~follows
\begin{equation}
 D_W(a)=((a+W/2)\bmod W)-W/2 .
\end{equation}
In the $s\times s$ cell of decoded location $i$, we average the offsets at the central four output pixels and divide by $s$. This converts their units to decoded pixels. We denote the periodic and tangent offsets by $e_u(i)$ and $c_u(i)$. For binary fields, all four samples must be valid for a supported endpoint. Pixel-level output support is kept separately.

\paragraph{Sampling between matches.}
The candidate locations can differ in textured regions and at motion boundaries. Substituting their arithmetic mean will discard the individual observations. Instead, for each neighbor we sample
\begin{align}
 d_u &= \left(D_w(c_{u,x}-e_{u,x}),\,c_{u,y}-e_{u,y}\right),\\
 p_{u,a}(i)&= i+e_u(i)+a\,d_u(i),\qquad
 a\in\{0,\tfrac38,\tfrac58,1\}.
\end{align}
The short arc in Fig.~\ref{fig:geometry}(c) interpolates linearly in ERP along the shorter longitude interval. For a match halfway between endpoints separated by $L$, the nearest sample lies $L/8$ away with our spacing and $L/6$ away with uniform thirds. Over the whole interval, the largest distance to a sample is $3L/16$ with our spacing and $L/6$ with thirds.

We compute luminance $Y$ with RGB weights $(0.2126,0.7152,0.0722)$ and write $L_t=Y(I_t)$. With periodic bilinear sampling $\mathcal S$, the signed measurement is
\begin{equation}
 z_{u,a}=v_{u,a}\clip_{[-1,1]}
 \bigl(8[\mathcal S(L_u,p_{u,a})-L_t]\bigr).
\end{equation}
At each endpoint $v_{u,a}$ uses the respective branch support. Interior samples require both endpoints. Endpoint flags distinguish missing matches from zero residuals. This step uses no reference images.

\paragraph{Moving the seam.}
Let $T_k$ denote a horizontal cyclic shift by $k$ pixels. Let $D$ denote the ERP head with triplet $I$, prediction $B$, decoded fields $U$ and output mask $M$. If those fields shift with the input, then
\begin{equation}
 D(T_k I,T_{sk}B,T_k U,T_{sk}M)=T_{sk}D(I,B,U,M),
 \label{eq:shift}
\end{equation}
for integer $k$. Wrapped reads commute with the shift. Latitude and subpixel order are unchanged. Circular convolutions, pixel shuffle and the pointwise update below preserve this relation. We test the complete pipeline because finite padding in the flow estimator can break it.

\subsection{A correction on the decoded grid}
\paragraph{Representing the prediction.}
Let $\mathcal P_s$ rearrange the $s^2$ pixels in each high-resolution cell into channels. The network sees the reconstruction through
\begin{equation}
 R_t=8\bigl[\mathcal P_s Y(B_t)-L_t\bigr].
\end{equation}
Only $R_t$ changes across predictors. Decoded contrast $8(L_t-\mathrm{avg}_{3\times3}L_t)$, cell mean of $\cos\phi$ and temporal observations are shared. Without $R_t$, two models that place an edge on opposite sides of its true location will receive the same update before clipping.

\paragraph{Shared prediction.}
The temporal input contains eight signed measurements, their eight magnitudes, four endpoint flags and two absolute endpoint differences. Together with local contrast, latitude and $R_t$, this gives $s^2+24$ channels. A $3\times3$ convolution maps this tensor to 48 features, followed by three residual blocks with two convolutions each. The input layer and the first convolution of each block use a leaky ReLU with slope 0.1. A final convolution produces $s^2$ channels, rearranged by pixel shuffle~\cite{espcn} to yield a scalar output per high-resolution pixel.

We reverse the signs of the signed inputs together, leaving magnitudes, geometry and support unchanged. If $f_\theta$ denotes the network with a final $0.16\tanh$ bound, $X$ is the input and $\bar X$ its sign reversal, we use
\begin{equation}
 r^+=f_\theta(X),\quad r^-=-f_\theta(\bar X),\quad
 r=\tfrac12(r^++r^-).
\end{equation}
For a dark edge and its contrast inverse, the correction should reverse direction. With fixed matches, inverting both the triplet and prediction gives $\bar X$. The shared passes enforce $r(\bar X)=-r(X)$ exactly.

\paragraph{Bounded RGB update.}
Let $M(p)$ indicate valid periodic matches to both neighbors at output pixel $p$. We add one common scalar to the three RGB channels, clip them separately, and blend with the frozen output,
\begin{align}
 C_t &= \clip_{[0,1]}(B_t+M r),\\
 \widehat B_t&=B_t+0.75(C_t-B_t).
 \label{eq:blend}
\end{align}
Each channel changes by at most 0.12. Center zeros all temporal features and sets $M=1$. The ERP head repeats the periodic measurement in all four slots per neighbor. It needs no tangent views or learned flow estimator.

\subsection{Training and selection}
We train the correction network from scratch. For a minibatch with $N$ crops, let $\ell_i$ denote mean squared luminance error of the clipped $C_t$ on crop $i$, and $\ell_w$ the squared error pooled across the batch with pixel weights $\cos\phi$ and divided by their sum. With $\epsilon=10^{-4}$, the objective is
\begin{align}
 \mathcal L_{\rm rec} &=
 \frac{1}{4N}\sum_i\log(\ell_i+\epsilon)
 +\frac14\log(\ell_w+\epsilon),\\
 \mathcal L &=\mathcal L_{\rm rec}
 +4\,\operatorname{mean}\big[(r^+-r^-)^2\big].
\end{align}
The per-crop term limits domination by high-error textures. The pooled term retains sensitivity to absolute error in regions with large spherical area. The consistency penalty encourages both signed evaluations to yield the same correction. Training scores the clipped candidate. Validation and testing use the fixed blend in Eq.~\ref{eq:blend}.

We sample $32\times32$ decoded cores with an eight-pixel context on each side, wrap longitude and replicate boundary rows. Flips permute the packed subpixels consistently. We randomly reverse the temporal order. For the first 1,500 updates, 12 crops per batch use the inference fractions, four draw two sorted eighths per neighbor, four repeat the ERP endpoint and four repeat the tangent endpoint. The final 600 updates use the inference locations. A single-projection control receives its own repeated endpoints during both training~and~inference.

\section{Experiments}
\label{sec:experiments}
\begin{table*}[t]
\centering
\caption{\textbf{Image SR with DCR-360 (Full).} Each cell gives corrected WS-PSNR, WS-PSNR gain and Y-PSNR gain in dB. Gains compare with the frozen model on the same 1,880 frames from ODVista20 (A) or 600 frames from OpenSAL100 (B).}
\label{tab:main}
\begingroup
\footnotesize
\setlength{\tabcolsep}{2.5pt}
\renewcommand{\arraystretch}{1.14}
\resizebox{\textwidth}{!}{%
\begin{tabular}{@{}clcccccc@{}}
\toprule
& & \multicolumn{3}{c}{\textbf{A: ODVista20}}
  & \multicolumn{3}{c}{\textbf{B: OpenSAL100}}\\
\cmidrule(lr){3-5}\cmidrule(l){6-8}
\multirow{2}{*}{Scale}
& \multirow{2}{*}{Backbone}
& QP32 & QP37 & QP42
& QP32 & QP37 & QP42\\
& &
$WS/\Delta WS/\Delta Y$ &
$WS/\Delta WS/\Delta Y$ &
$WS/\Delta WS/\Delta Y$ &
$WS/\Delta WS/\Delta Y$ &
$WS/\Delta WS/\Delta Y$ &
$WS/\Delta WS/\Delta Y$\\
\midrule
\multirow{4}{*}{$\times2$}
& EDSR & 28.002\,/\,+0.281\,/\,+0.333 & 26.425\,/\,+0.315\,/\,+0.360 & 24.714\,/\,+0.296\,/\,+0.345 & 29.284\,/\,+0.270\,/\,+0.324 & 27.604\,/\,+0.289\,/\,+0.338 & 25.770\,/\,+0.279\,/\,+0.318\\
& RCAN & 27.997\,/\,+0.291\,/\,+0.346 & 26.421\,/\,+0.329\,/\,+0.375 & 24.712\,/\,+0.305\,/\,+0.354 & 29.264\,/\,+0.294\,/\,+0.351 & 27.595\,/\,+0.320\,/\,+0.373 & 25.764\,/\,+0.302\,/\,+0.345\\
& SwinIR & 27.998\,/\,+0.295\,/\,+0.348 & 26.420\,/\,+0.331\,/\,+0.376 & 24.711\,/\,+0.305\,/\,+0.354 & 29.272\,/\,+0.294\,/\,+0.353 & 27.600\,/\,+0.315\,/\,+0.369 & 25.768\,/\,+0.297\,/\,+0.340\\
& HAT & 28.021\,/\,+0.288\,/\,+0.338 & 26.425\,/\,+0.327\,/\,+0.371 & 24.710\,/\,+0.305\,/\,+0.352 & 29.300\,/\,+0.289\,/\,+0.345 & 27.607\,/\,+0.315\,/\,+0.367 & 25.765\,/\,+0.298\,/\,+0.339\\
\midrule
\multirow{4}{*}{$\times4$}
& EDSR & 24.859\,/\,+0.187\,/\,+0.240 & 23.855\,/\,+0.249\,/\,+0.307 & 22.603\,/\,+0.242\,/\,+0.296 & 25.689\,/\,+0.188\,/\,+0.236 & 24.618\,/\,+0.242\,/\,+0.284 & 23.279\,/\,+0.243\,/\,+0.273\\
& RCAN & 24.853\,/\,+0.210\,/\,+0.273 & 23.848\,/\,+0.266\,/\,+0.326 & 22.598\,/\,+0.249\,/\,+0.305 & 25.668\,/\,+0.237\,/\,+0.293 & 24.596\,/\,+0.281\,/\,+0.329 & 23.261\,/\,+0.266\,/\,+0.303\\
& SwinIR & 24.864\,/\,+0.189\,/\,+0.241 & 23.857\,/\,+0.253\,/\,+0.310 & 22.604\,/\,+0.245\,/\,+0.299 & 25.688\,/\,+0.194\,/\,+0.242 & 24.621\,/\,+0.246\,/\,+0.291 & 23.283\,/\,+0.249\,/\,+0.280\\
& HAT & 24.883\,/\,+0.177\,/\,+0.225 & 23.863\,/\,+0.246\,/\,+0.298 & 22.607\,/\,+0.242\,/\,+0.296 & 25.716\,/\,+0.172\,/\,+0.221 & 24.629\,/\,+0.235\,/\,+0.281 & 23.285\,/\,+0.246\,/\,+0.283\\
\bottomrule
\end{tabular}%
}
\endgroup
\end{table*}
\begin{table*}[t]
\centering
\caption{\textbf{Video SR at $\times4$.} Four video models reuse the SwinIR Full head at matched QP. The bicubic reference uses its own ERP head. $T$ counts input frames. Gains compare each output with its own frozen predictor.}
\label{tab:videoMain}
\begingroup
\footnotesize
\setlength{\tabcolsep}{2.5pt}
\renewcommand{\arraystretch}{1.14}
\resizebox{\textwidth}{!}{%
\begin{tabular}{@{}lccccccc@{}}
\toprule
& & \multicolumn{3}{c}{\textbf{A: ODVista20}}
  & \multicolumn{3}{c}{\textbf{B: OpenSAL100}}\\
\cmidrule(lr){3-5}\cmidrule(l){6-8}
\multirow{2}{*}{Backbone}
& \multirow{2}{*}{$T$}
& QP32 & QP37 & QP42
& QP32 & QP37 & QP42\\
& &
$WS/\Delta WS/\Delta Y$ &
$WS/\Delta WS/\Delta Y$ &
$WS/\Delta WS/\Delta Y$ &
$WS/\Delta WS/\Delta Y$ &
$WS/\Delta WS/\Delta Y$ &
$WS/\Delta WS/\Delta Y$\\
\midrule
BasicVSR & 3 & 24.857\,/\,+0.224\,/\,+0.266 & 23.853\,/\,+0.278\,/\,+0.323 & 22.602\,/\,+0.256\,/\,+0.308 & 25.670\,/\,+0.204\,/\,+0.237 & 24.616\,/\,+0.253\,/\,+0.280 & 23.286\,/\,+0.250\,/\,+0.272\\
STDAN & 3 & 24.837\,/\,+0.244\,/\,+0.281 & 23.835\,/\,+0.292\,/\,+0.334 & 22.593\,/\,+0.260\,/\,+0.309 & 25.647\,/\,+0.234\,/\,+0.267 & 24.593\,/\,+0.274\,/\,+0.304 & 23.270\,/\,+0.259\,/\,+0.283\\
BasicVSR++ & 3 & 24.860\,/\,+0.206\,/\,+0.246 & 23.855\,/\,+0.260\,/\,+0.303 & 22.607\,/\,+0.247\,/\,+0.297 & 25.689\,/\,+0.188\,/\,+0.221 & 24.626\,/\,+0.233\,/\,+0.262 & 23.294\,/\,+0.237\,/\,+0.261\\
EDVR-M & 5 & 24.822\,/\,+0.232\,/\,+0.282 & 23.835\,/\,+0.275\,/\,+0.321 & 22.595\,/\,+0.246\,/\,+0.294 & 25.535\,/\,+0.222\,/\,+0.258 & 24.548\,/\,+0.245\,/\,+0.272 & 23.263\,/\,+0.221\,/\,+0.241\\
\midrule
Bicubic + ERP & 3 & 24.772\,/\,+0.381\,/\,+0.470 & 23.828\,/\,+0.248\,/\,+0.314 & 22.609\,/\,+0.172\,/\,+0.225 & 25.513\,/\,+0.505\,/\,+0.592 & 24.533\,/\,+0.287\,/\,+0.354 & 23.263\,/\,+0.144\,/\,+0.190\\
\bottomrule
\end{tabular}%
}
\endgroup
\end{table*}

\subsection{Datasets and Evaluation Protocol}

\paragraph{Derived compressed SR.}
A uses the 20 official ODVista test videos~\cite{odvista}, and B uses a fixed 100-video subset of OpenSAL360~\cite{opensal}.
We refer to these evaluated subsets as ODVista20 and OpenSAL100.
Source frames are normalized to a $1024\times512$ output grid.
Lanczos downsampling creates the $\times2$ and $\times4$ inputs. HEVC compression~\cite{hevc} uses QP32/37/42, medium preset, GOP32, three B-frames, and disabled scene cuts.
The decoded low-resolution frames are fed to the native SR networks and the fixed correspondence pipeline.
This fixed-QP degradation differs from the ODVista challenge protocol~\cite{odvista_challenge}.
OpenSAL targets retain their original compression artifacts.

With zero-based indexing, A uses frames 3--96 of 100 and B uses frames 8, 9, 24, 25, 40 and 41 of 48. We fit on nine ODVista training clips and validate on three others (016, 056 and 078).

\paragraph{Backbones and training.}
We use released EDSR, RCAN, SwinIR and HAT checkpoints~\cite{edsr,rcan,swinir,hat}. SR training resources such as DIV2K are distinct from our adaptation data~\cite{div2k}.
The native backbones remain unchanged in the main and adapter experiments.

We use centers 8, 24 and 40 of each training and validation video. We train one head per ISR backbone, scale and QP (Table~\ref{tab:main}). We use AdamW~\cite{adamw} with batch size 24, weight decay $10^{-4}$ and cosine decay from $4.5\times10^{-4}$ to $10^{-5}$ over 2,100 steps. An exponential moving average uses update fraction $\max(1/j,0.02)$ at step $j$. Every 300 steps we evaluate the averaged model on the nine validation frames and select the checkpoint maximizing the smaller of the Y and WS gains. We use the selected checkpoint on both datasets. Repeated runs use independent random initializations.

\paragraph{Metrics.}
Y-PSNR gain is the mean per-frame PSNR difference.
For area-weighted luminance MSE $m_i^w$ on frame $i$~\cite{wspsnr}, the WS-PSNR gain is
\begin{equation}
\Delta WS=
10\log_{10}
\frac{\sum_i m_{i,\mathrm{base}}^w}
     {\sum_i m_{i,\mathrm{method}}^w}.
\label{eq:metric}
\end{equation}
SSIM-Y uses an $11\times11$ Gaussian window with $\sigma=1.5$ and valid support~\cite{ssim}.
We resample videos jointly across methods and recompute both gains for 10,000 bootstrap draws with fixed checkpoints.

\begin{figure*}[t]
\centering
\includegraphics[pagebox=cropbox,clip,width=.995\linewidth]{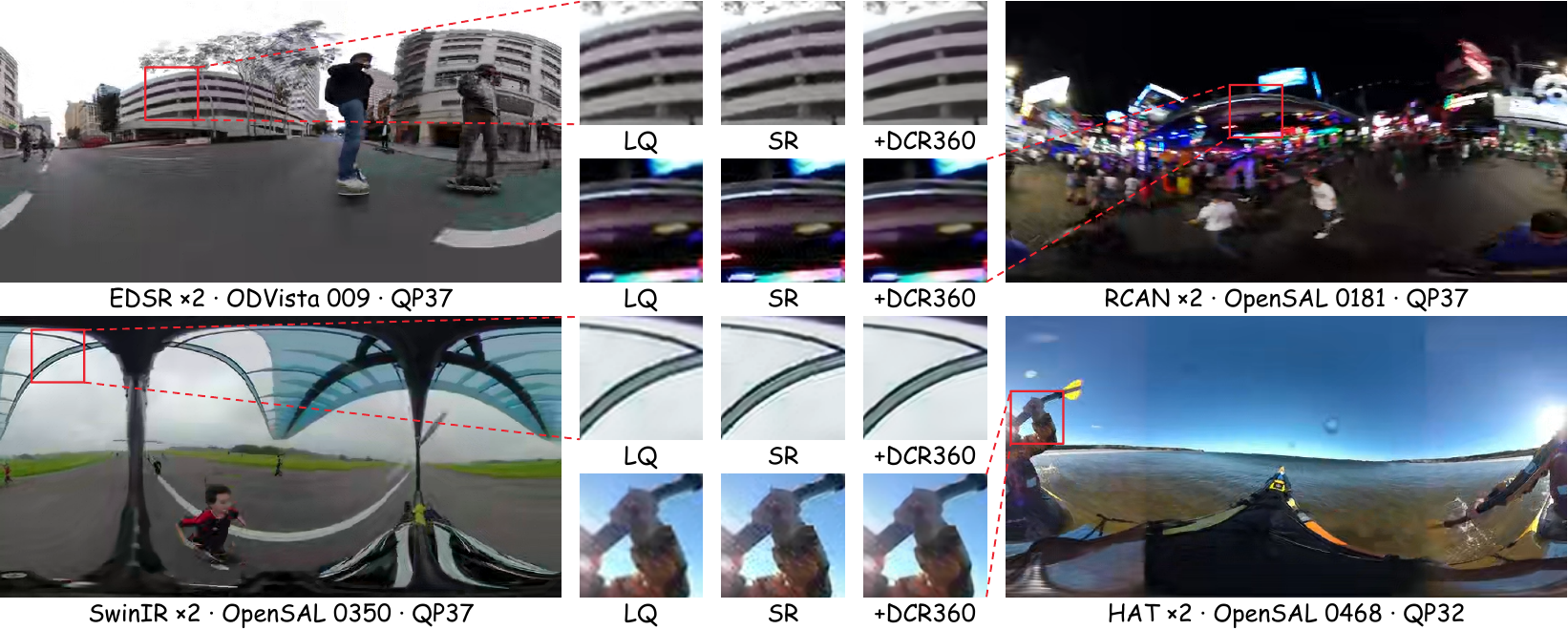}
\caption{\textbf{Image super-resolution at $\times2$.}
Red boxes on the frozen SR panoramas mark
$96\times96$ regions.
Each row of crops shows the bicubic-upsampled
decoded input (LQ), the frozen prediction (SR)
and the corrected output (+DCR360).}
\label{fig:qualitative}
\end{figure*}
\subsection{Transfer across frozen predictors}
\paragraph{Image super-resolution.}
Across all 48 settings in Table~\ref{tab:main}, the four image models gain 0.221--0.376~dB in Y and 0.172--0.331~dB in WS. Gains in $10^3\Delta$SSIM-Y span 6.43--14.41. At $\times2$, Y gains peak at QP37 on both datasets. Stronger compression leaves more error to correct but degrades the observations used for correction.

\paragraph{Video super-resolution.}
At each QP, we replace only $B_t$ in the SwinIR $\times4$ adapter (Table~\ref{tab:videoMain}). BasicVSR~\cite{basicvsr}, STDAN~\cite{an2026spatio} and BasicVSR++~\cite{basicvsrpp} use three frames with propagation reset per window. EDVR-M~\cite{edvr} uses five. The adapter takes the central triplet and RGB prediction.

All 24 video settings improve in Y, WS and SSIM-Y. Full improves Y for 2,876 of 2,880 image and 1,430 of 1,440 video pairs. The largest Y losses are 0.085~dB for images and 0.122~dB for video.

\begin{table}[tb]
\centering
\caption{\textbf{With DCR-360, planar RLFN and IMDN overtake the panoramic model BPOSR.} Y-PSNR / WS-PSNR (dB) at $\times4$, QP42. Baselines use one frame and adapted models use three. M counts all parameters in millions, including frozen weights.}
\label{tab:small_transfer}
\begingroup\scriptsize\setlength{\tabcolsep}{1pt}
\begin{tabular*}{\columnwidth}{@{\extracolsep{\fill}}llrcc@{}}
\toprule
Method & Domain & M & ODVista20 & OpenSAL100 \\
\midrule
BPOSR & Panoramic & 2.193 & 24.225 / 22.448 & 24.198 / 23.183 \\
RLFN & Planar & 0.317 & 24.122 / 22.368 & 24.114 / 23.068 \\
\dcrrow
RLFN + DCR-360 & Planar & 1.456 & 24.415 / 22.609 & 24.371 / 23.298 \\ 
IMDN & Planar & 0.715 & 24.125 / 22.369 & 24.115 / 23.064 \\
\dcrrow
IMDN + DCR-360 & Planar & 1.854 & 24.413 / 22.608 & 24.372 / 23.296 \\
\midrule
\dcrrow
BPOSR + DCR-360 & Panoramic & 3.332 & 24.386 / 22.567 & 24.276 / 23.229 \\
\bottomrule
\end{tabular*}
\endgroup
\end{table}

\paragraph{Reading the visual evidence.}
In Fig.~\ref{fig:qualitative}, DCR-360 smooths the jagged facade edges in EDSR and the canopy frame in SwinIR. A shared luminance offset limits color correction, and missing textures remain difficult to recover.

\paragraph{Lightweight planar backbones.}
RLFN~\cite{kong2022rlfn} and IMDN~\cite{hui2019imdn} trail BPOSR~\cite{bposr} on both datasets (Table~\ref{tab:small_transfer}). Transferring the same SwinIR adapter to all three without retraining reverses this ranking on both datasets.

With identical three-frame inputs, adapted RLFN leads adapted BPOSR by 0.042~dB in WS-PSNR on ODVista20 and 0.069~dB on OpenSAL100. The full RLFN pipeline, including frozen \mbox{RAFT-Small}, uses 33.6\% fewer parameters than the original BPOSR model.

\subsection{Where should adaptation take place?}
\begin{table}[tb]
\centering
\caption{\textbf{Adaptation strategies.} Y-PSNR / WS-PSNR gains (dB) at $\times4$, QP42 over frozen backbones. For BasicVSR, we transfer the center-only and DCR-360 heads from SwinIR as in Table~\ref{tab:transfer}. $T$ counts frames and M denotes millions of trainable parameters.}\label{tab:controls}
\begingroup\footnotesize\setlength{\tabcolsep}{1.5pt}
\begin{tabular*}{\columnwidth}{@{\extracolsep{\fill}}lcrcc@{}}
\toprule
Method & $T$ & M & ODVista20 & OpenSAL100\\
\midrule
\multicolumn{5}{@{}l}{\textbf{EDSR}}\\
-Full FT & 1 & 43.0899 & +0.251 / +0.198 & +0.268 / +0.231\\
-Expansion & 1 & 0.1485 & +0.207 / +0.156 & +0.150 / +0.142\\
-Center only & 1 & 0.1490 & +0.271 / +0.199 & +0.274 / +0.234\\
\dcrrow
-DCR-360 & 3 & 0.1490 & +0.296 / +0.242 & +0.273 / +0.243\\
\midrule
\multicolumn{5}{@{}l}{\textbf{RCAN}}\\
-Full FT & 1 & 15.5924 & +0.291 / +0.233 & +0.363 / +0.303\\
-Expansion & 1 & 0.1481 & +0.214 / +0.170 & +0.167 / +0.161\\
-Center only & 1 & 0.1490 & +0.280 / +0.207 & +0.306 / +0.258\\
\dcrrow
-DCR-360 & 3 & 0.1490 & +0.305 / +0.249 & +0.303 / +0.266\\
\midrule
\multicolumn{5}{@{}l}{\textbf{BasicVSR}}\\
-Full FT
& 3 & 6.2913 & +0.319 / +0.273 & +0.293 / +0.271\\
-Expansion
& 3 & 0.1481 & +0.277 / +0.223 & +0.271 / +0.249\\
-Center only
& 3 & 0.1490 & +0.283 / +0.213 & +0.272 / +0.239\\
\dcrrow
-DCR-360
& 3 & 0.1490 & +0.308 / +0.256 & +0.272 / +0.250\\
\bottomrule
\end{tabular*}
\endgroup
\end{table}
At 2,100 updates (Table~\ref{tab:controls}), Center beats expansion on both image models. Full beats fine-tuning on EDSR but trails it on BasicVSR. On RCAN, Full gains 0.249/0.266~dB on A/B versus 0.233/0.303 for fine-tuning. On SwinIR, Full raises the median time per triplet from 240.2 to 264.9~ms (+10.3\%) (Table~\ref{tab:timing}).

\subsection{What do neighboring frames contribute?}
\begin{table}[tb]
\centering
\caption{\textbf{Gains of Full over two baselines on ODVista20.} Y-PSNR and WS-PSNR differences (dB) for SwinIR at QP42, averaged over three independent runs with paired 95\% video intervals.}\label{tab:ablation}
\begingroup\footnotesize\setlength{\tabcolsep}{1.5pt}
\begin{tabular*}{\columnwidth}{@{\extracolsep{\fill}}lcc@{}}
\toprule
Scale & Extra Y & Extra WS\\
\midrule
\multicolumn{3}{@{}l}{\textit{(a) Full vs.\ center only}}\\
$\times 2$ & 0.0465 [0.0244, 0.0686] & 0.0647 [0.0434, 0.0880]\\
$\times 4$ & 0.0258 [0.0103, 0.0413] & 0.0427 [0.0278, 0.0589]\\
\midrule
\multicolumn{3}{@{}l}{\textit{(b) Full vs.\ fixed fusion}}\\
$\times 2$ & 0.2353 [0.1882, 0.2834] & 0.1794 [0.1281, 0.2448]\\
$\times 4$ & 0.1741 [0.1274, 0.2266] & 0.1276 [0.0858, 0.1775]\\
\bottomrule
\end{tabular*}
\endgroup
\end{table}
\begin{table}[tb]
\centering
\caption{\textbf{Neighbor, projection and sampling ablations.} Y-PSNR / WS-PSNR gains (dB) over frozen SwinIR at $\times4$, QP42. Full matches Table~\ref{tab:main}. Fixed rules keep the same sampling positions at every training step.}
\label{tab:features}
\begingroup\footnotesize\setlength{\tabcolsep}{1.5pt}
\begin{tabular*}{\columnwidth}{@{\extracolsep{\fill}}lcc@{}}
\toprule
Variant & ODVista20 & OpenSAL100\\
\midrule
Center only & +0.273 / +0.202 & +0.260 / +0.219\\
Past only & +0.274 / +0.214 & +0.279 / +0.234\\
Future only & +0.289 / +0.238 & +0.269 / +0.235\\
ERP only & +0.277 / +0.223 & +0.262 / +0.231\\
Tangent only & +0.293 / +0.232 & +0.264 / +0.239\\
\midrule
Endpoints only & +0.261 / +0.213 & +0.236 / +0.217\\
Uniform (fixed) & +0.277 / +0.234 & +0.257 / +0.227\\
Short-arc (fixed) & +0.288 / +0.234 & +0.269 / +0.238\\
\midrule
\dcrrow
Full & +0.299 / +0.245 & +0.280 / +0.249\\
\bottomrule
\end{tabular*}\endgroup
\end{table}
Center accounts for most of the gain. Across three runs, neighbors and masking add 0.0647 and 0.0427~dB in WS on A at $\times2$ and $\times4$ (Table~\ref{tab:ablation}). In Table~\ref{tab:features}, the future frame gives higher Y on A and the past frame on B. Full leads both single-neighbor heads in Y and WS.

\paragraph{Projection and flow.}
In Table~\ref{tab:features}, Full gains 0.022/0.018~dB in WS over ERP and 0.013/0.010~dB over tangent on A/B. Flow and support differ across branches.

\paragraph{Where to sample.}
Adding the two fixed short-arc samples to the endpoints improves WS by 0.021~dB on both sets (Table~\ref{tab:features}). Against uniform thirds, the fixed short arc gains 0.011/0.012~dB in Y on A/B. WS is unchanged on A and improves by 0.011~dB on B. Across 24 panorama--rotation pairs, adding the same two samples at fixed endpoints raises half-pixel coverage from 76.85\% to 78.01\% (Appendix~\ref{app:known}).

\subsection{Does the panorama seam matter?}
\begin{table}[tb]
\centering
\caption{\textbf{Geometry and alignment.} SwinIR at $\times4$, QP42. Mean WS differences (dB) across three independent runs, with paired 95\% video intervals. Shared restricts the comparison to pixels valid in both seam masks.}
\label{tab:quality}
\begingroup\footnotesize\setlength{\tabcolsep}{.7pt}
\begin{tabular*}{\columnwidth}{@{\extracolsep{\fill}}lrr@{}}
\toprule
Region & ODVista20 & OpenSAL100\\
\midrule
\multicolumn{3}{@{}l}{\emph{Gain from wrapping alone over planar boundaries}}\\
Full frame & $0.0078\,[0.0051,0.0109]$ & $0.0064\,[0.0055,0.0075]$\\
Seam & $0.1162\,[0.0827,0.1499]$ & $0.0847\,[0.0714,0.0996]$\\
Shared & $0.0432\,[0.0335,0.0554]$ & $0.0410\,[0.0348,0.0479]$\\
$|\phi|\geq60^\circ$ & $0.0071\,[0.0044,0.0113]$ & $0.0076\,[0.0062,0.0090]$\\
\midrule
\multicolumn{3}{@{}l}{\emph{Boundary loss avoided by wrapping}}\\
All & $0.0627\,[0.0418,0.0895]$ & $0.0488\,[0.0402,0.0581]$\\
Shared & $0.0231\,[0.0164,0.0338]$ & $0.0207\,[0.0162,0.0256]$\\
\midrule
\multicolumn{3}{@{}l}{\emph{ERP vs. refitted zero flow with identical masks}}\\
Full frame & $0.0146\,[0.0076,0.0224]$ & $0.0151\,[0.0108,0.0199]$\\
\bottomrule
\end{tabular*}
\endgroup
\end{table}
\begin{figure}[tb]
\centering
\includegraphics[width=\linewidth]{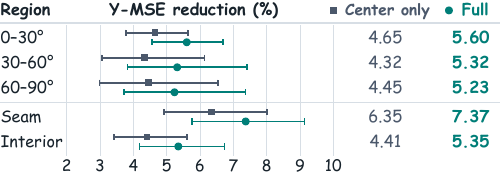}
\caption{\textbf{Regional gains on ODVista20.} Area-weighted Y-MSE reduction over frozen SwinIR ($\times4$, QP42) by absolute latitude and region, with paired 95\% video intervals.}
\label{fig:regions}
\end{figure}
With the same Farneb\"ack estimator, wrapping improves seam WS by 0.1162/0.0847~dB on A/B (Table~\ref{tab:quality}). We roll the triplet and prediction by $180^\circ$, recompute flow and undo the roll (Eq.~\ref{eq:shift}). Moving the central 64 columns to the seam costs planar alignment 0.0627/0.0488~dB. Wrapped WS changes by less than 0.0001~dB. Both effects persist on the shared set of valid pixels. On that set, wrapping improves seam WS by 0.0432/0.0410~dB on A/B. Over the entire frame, wrapping improves WS by only 0.0078/0.0064~dB on A/B.

To isolate motion, we set ERP displacements to zero in training and testing but keep all validity flags and output masks. Restoring alignment gains 0.0146/0.0151~dB globally. Figure~\ref{fig:regions} shows regional gains on ODVista20.

\subsection{What transfers across backbones?}
\begin{table}[tb]
\centering
\caption{\textbf{Transfer from SwinIR to video models.} WS gains (dB) at $\times4$, QP42. Each cell compares \emph{transfer / refit} on the same frozen video predictor.}
\label{tab:transfer}
\begingroup\footnotesize\setlength{\tabcolsep}{0.6pt}
\begin{tabular*}{\columnwidth}{@{\extracolsep{\fill}}llrrr@{}}
\toprule
Set & Backbone & Center & ERP & Full\\
\midrule
\multirow{4}{*}{A} & BasicVSR & 0.2132/0.2157 & 0.2408/0.2421 & 0.2559/0.2569\\
 & STDAN & 0.2177/0.2230 & 0.2446/0.2499 & 0.2599/0.2652\\
 & BasicVSR++ & 0.2040/0.2040 & 0.2320/0.2333 & 0.2473/0.2477\\
 & EDVR-M & 0.2025/0.2075 & 0.2322/0.2383 & 0.2464/0.2507\\
\midrule
\multirow{4}{*}{B} & BasicVSR & 0.2393/0.2436 & 0.2371/0.2382 & 0.2498/0.2507\\
 & STDAN & 0.2485/0.2597 & 0.2449/0.2523 & 0.2587/0.2666\\
 & BasicVSR++ & 0.2262/0.2257 & 0.2245/0.2252 & 0.2374/0.2365\\
 & EDVR-M & 0.2056/0.2198 & 0.2078/0.2215 & 0.2205/0.2346\\
\bottomrule
\end{tabular*}
\endgroup
\end{table}
\begin{figure}[t]
\centering
\includegraphics[width=\linewidth]{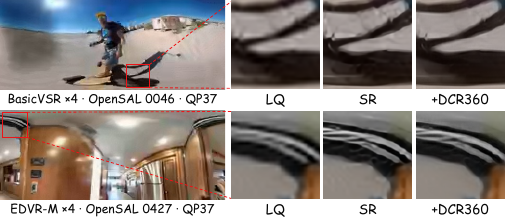}
\caption{\textbf{Video SR on OpenSAL100.} Red boxes mark $96\times96$ crops in frames 40 (top) and 9 (bottom).}
\label{fig:video}
\end{figure}
We compare transferred and refitted heads on identical frozen video outputs (Table~\ref{tab:transfer}). At QP42, transferred Full beats ERP by 0.0142--0.0153~dB on A and 0.0127--0.0138~dB on B. At QP37, it smooths the shadow edge in BasicVSR and reduces ripples in EDVR-M (Fig.~\ref{fig:video}).

\paragraph{Full versus Center.}
Full gains 0.0422--0.0439~dB on A and 0.0102--0.0149~dB on B over Center. On B, ERP trails Center on three models. Full beats both and also improves on an unaligned RGB head of similar size (Table~\ref{tab:rgb}).

\paragraph{Target information.}
Replacing SwinIR's $R_t$ with the target residual adds 0.0172--0.0982~dB in ERP. A retrained control sees only decoded inputs before the RGB skip. ERP beats it on 477 of 480 clip--model pairs (Table~\ref{tab:target}).

\paragraph{Two-pass inference.}
With paired training and two passes, $R_t$ beats concatenated inputs by 0.0069/0.0096~dB on A/B for BasicVSR++ (Table~\ref{tab:signed}). Across four models, sign reversal beats horizontal flipping in 1,437 of 1,440 clip--model--QP comparisons at the same pass count (Table~\ref{tab:equaltime}).

\paragraph{Transfer versus refitting.}
The absolute gap for Full is at most 0.0141~dB (Table~\ref{tab:transfer}). At twice the resolution, ERP retains over 93\% of the refitted head's spherical MSE reduction on BasicVSR++ (Table~\ref{tab:joint}).

\section{Conclusion and limitations}
DCR-360 refines a frozen model's output using panoramic geometry and a residual specific to its prediction. One SwinIR adapter per QP improves four video models. Wrapping improves seam alignment. On SwinIR at $\times4$, QP42, combining ERP and tangent matches beats either alone in WS.

At $\times4$, adapted video models beat adapted bicubic in WS in all 16 QP32 and QP37 comparisons but trail it on A at QP42 (Table~\ref{tab:videoMain}). There, adapted BasicVSR++ reaches 22.607~dB versus 22.609~dB for bicubic with ERP.

The adapter needs one future frame and corrects only luminance. Our transfer results apply to short windows at matched HEVC QPs. Gains may change with continuous propagation or other codecs.

\clearpage
\bibliographystyle{icml2027}
\bibliography{references}

\begin{thebibliography}{62}
\providecommand{\natexlab}[1]{#1}
\providecommand{\url}[1]{\texttt{#1}}
\expandafter\ifx\csname urlstyle\endcsname\relax
  \providecommand{\doi}[1]{doi: #1}\else
  \providecommand{\doi}{doi: \begingroup \urlstyle{rm}\Url}\fi

\bibitem[An et~al.(2026)An, Zhang, Zhao, Zhang, and Xiong]{an2026spatio}
An, H., Zhang, X., Zhao, S., Zhang, L., and Xiong, R.
\newblock Spatio-temporal distortion aware omnidirectional video super-resolution.
\newblock In \emph{Proceedings of the AAAI Conference on Artificial Intelligence}, volume~40, pp.\  2309--2317, 2026.

\bibitem[Blau \& Michaeli(2018)Blau and Michaeli]{perceptiondistortion}
Blau, Y. and Michaeli, T.
\newblock The perception-distortion tradeoff.
\newblock In \emph{Proceedings of the IEEE Conference on Computer Vision and Pattern Recognition (CVPR)}, June 2018.

\bibitem[Bryncev et~al.(2026)Bryncev, Moskalenko, Shilovskaya, Kosmynin, and Vatolin]{opensal}
Bryncev, A., Moskalenko, A., Shilovskaya, K., Kosmynin, I., and Vatolin, D.
\newblock Opensal360: Open-source crowdsourcing platform for omnidirectional video saliency collection.
\newblock \emph{arXiv preprint arXiv:2609.21480}, 2026.
\newblock URL \url{https://arxiv.org/abs/2609.21480}.

\bibitem[Cao et~al.(2023)Cao, Mou, Yu, Wang, Zheng, Zhang, Dong, Li, Shan, Timofte, et~al.]{ntire360}
Cao, M., Mou, C., Yu, F., Wang, X., Zheng, Y., Zhang, J., Dong, C., Li, G., Shan, Y., Timofte, R., et~al.
\newblock {NTIRE} 2023 challenge on $360^\circ$ omnidirectional image and video super-resolution: Datasets, methods and results.
\newblock In \emph{IEEE/CVF Conference on Computer Vision and Pattern Recognition Workshops (CVPRW)}, pp.\  1731--1745, 2023.
\newblock \doi{10.1109/CVPRW59228.2023.00174}.

\bibitem[Chan et~al.(2021)Chan, Wang, Yu, Dong, and Loy]{basicvsr}
Chan, K. C.~K., Wang, X., Yu, K., Dong, C., and Loy, C.~C.
\newblock {BasicVSR}: The search for essential components in video super-resolution and beyond.
\newblock In \emph{Proceedings of the IEEE/CVF Conference on Computer Vision and Pattern Recognition}, pp.\  4947--4956, 2021.
\newblock URL \url{https://openaccess.thecvf.com/content/CVPR2021/html/Chan_BasicVSR_The_Search_for_Essential_Components_in_Video_Super-Resolution_and_CVPR_2021_paper.html}.

\bibitem[Chan et~al.(2022)Chan, Zhou, Xu, and Loy]{basicvsrpp}
Chan, K. C.~K., Zhou, S., Xu, X., and Loy, C.~C.
\newblock {BasicVSR++}: Improving video super-resolution with enhanced propagation and alignment.
\newblock In \emph{Proceedings of the IEEE/CVF Conference on Computer Vision and Pattern Recognition}, pp.\  5972--5981, 2022.
\newblock URL \url{https://openaccess.thecvf.com/content/CVPR2022/html/Chan_BasicVSR_Improving_Video_Super-Resolution_With_Enhanced_Propagation_and_Alignment_CVPR_2022_paper.html}.

\bibitem[Chen et~al.(2022)Chen, Ge, Tong, Wang, Song, Wang, and Luo]{adaptformer}
Chen, S., Ge, C., Tong, Z., Wang, J., Song, Y., Wang, J., and Luo, P.
\newblock Adaptformer: Adapting vision transformers for scalable visual recognition.
\newblock \emph{arXiv preprint arXiv:2205.13535}, 2022.
\newblock URL \url{https://arxiv.org/abs/2205.13535}.

\bibitem[Chen et~al.(2023)Chen, Wang, Zhou, Qiao, and Dong]{hat}
Chen, X., Wang, X., Zhou, J., Qiao, Y., and Dong, C.
\newblock Activating more pixels in image super-resolution transformer.
\newblock In \emph{Proceedings of the IEEE/CVF Conference on Computer Vision and Pattern Recognition (CVPR)}, pp.\  22367--22377, June 2023.

\bibitem[Coors et~al.(2018)Coors, Condurache, and Geiger]{spherenet}
Coors, B., Condurache, A.~P., and Geiger, A.
\newblock {SphereNet}: Learning spherical representations for detection and classification in omnidirectional images.
\newblock In \emph{European Conference on Computer Vision (ECCV)}, pp.\  525--541, 2018.
\newblock \doi{10.1007/978-3-030-01240-3_32}.

\bibitem[Dai et~al.(2017)Dai, Qi, Xiong, Li, Zhang, Hu, and Wei]{dcn}
Dai, J., Qi, H., Xiong, Y., Li, Y., Zhang, G., Hu, H., and Wei, Y.
\newblock Deformable convolutional networks.
\newblock In \emph{Proceedings of the IEEE International Conference on Computer Vision (ICCV)}, Oct 2017.

\bibitem[Dai et~al.(2019)Dai, Cai, Zhang, Xia, and Zhang]{san}
Dai, T., Cai, J., Zhang, Y., Xia, S.-T., and Zhang, L.
\newblock Second-order attention network for single image super-resolution.
\newblock In \emph{Proceedings of the IEEE/CVF Conference on Computer Vision and Pattern Recognition (CVPR)}, June 2019.

\bibitem[Deng et~al.(2020)Deng, Wang, Pu, and Zhuo]{stdf}
Deng, J., Wang, L., Pu, S., and Zhuo, C.
\newblock Spatio-temporal deformable convolution for compressed video quality enhancement.
\newblock In \emph{Proceedings of the AAAI Conference on Artificial Intelligence}, volume~34, pp.\  10696--10703, 2020.
\newblock \doi{10.1609/aaai.v34i07.6697}.
\newblock URL \url{https://ojs.aaai.org/index.php/AAAI/article/view/6697}.

\bibitem[Deng et~al.(2021)Deng, Wang, Xu, Guo, Song, and Yang]{launet}
Deng, X., Wang, H., Xu, M., Guo, Y., Song, Y., and Yang, L.
\newblock {LAU-Net}: Latitude adaptive upscaling network for omnidirectional image super-resolution.
\newblock In \emph{Proceedings of the IEEE/CVF Conference on Computer Vision and Pattern Recognition}, pp.\  9189--9198, 2021.
\newblock URL \url{https://openaccess.thecvf.com/content/CVPR2021/html/Deng_LAU-Net_Latitude_Adaptive_Upscaling_Network_for_Omnidirectional_Image_Super-Resolution_CVPR_2021_paper.html}.

\bibitem[Dong et~al.(2014)Dong, Loy, He, and Tang]{srcnn}
Dong, C., Loy, C.~C., He, K., and Tang, X.
\newblock Image super-resolution using deep convolutional networks.
\newblock \emph{arXiv preprint arXiv:1501.00092}, 2014.
\newblock URL \url{https://arxiv.org/abs/1501.00092}.

\bibitem[Eder et~al.(2020)Eder, Shvets, Lim, and Frahm]{tangentimages}
Eder, M., Shvets, M., Lim, J., and Frahm, J.-M.
\newblock Tangent images for mitigating spherical distortion.
\newblock In \emph{Proceedings of the IEEE/CVF Conference on Computer Vision and Pattern Recognition}, pp.\  12426--12434, 2020.
\newblock URL \url{https://openaccess.thecvf.com/content_CVPR_2020/html/Eder_Tangent_Images_for_Mitigating_Spherical_Distortion_CVPR_2020_paper.html}.

\bibitem[Farneback(2003)]{farneback}
Farneback, G.
\newblock Two-frame motion estimation based on polynomial expansion.
\newblock In \emph{Image Analysis: 13th Scandinavian Conference, SCIA 2003}, volume 2749 of \emph{Lecture Notes in Computer Science}, pp.\  363--370. Springer, 2003.
\newblock \doi{10.1007/3-540-45103-X_50}.

\bibitem[He et~al.(2025)He, Quan, Wu, Wang, Zhou, and Li]{mfdlut}
He, G., Quan, G., Wu, C., Wang, S., Zhou, D., and Li, Y.
\newblock Multi-frame deformable look-up table for compressed video quality enhancement.
\newblock In \emph{Proceedings of the AAAI Conference on Artificial Intelligence}, volume~39, pp.\  3392--3400, 2025.
\newblock \doi{10.1609/aaai.v39i3.32351}.
\newblock URL \url{https://ojs.aaai.org/index.php/AAAI/article/view/32351}.

\bibitem[Houlsby et~al.(2019)Houlsby, Giurgiu, Jastrzebski, Morrone, de~Laroussilhe, Gesmundo, Attariyan, and Gelly]{houlsby}
Houlsby, N., Giurgiu, A., Jastrzebski, S., Morrone, B., de~Laroussilhe, Q., Gesmundo, A., Attariyan, M., and Gelly, S.
\newblock Parameter-efficient transfer learning for nlp.
\newblock \emph{arXiv preprint arXiv:1902.00751}, 2019.
\newblock URL \url{https://arxiv.org/abs/1902.00751}.

\bibitem[Hu et~al.(2021)Hu, Shen, Wallis, Allen-Zhu, Li, Wang, Wang, and Chen]{lora}
Hu, E.~J., Shen, Y., Wallis, P., Allen-Zhu, Z., Li, Y., Wang, S., Wang, L., and Chen, W.
\newblock Lora: Low-rank adaptation of large language models.
\newblock \emph{arXiv preprint arXiv:2106.09685}, 2021.
\newblock URL \url{https://arxiv.org/abs/2106.09685}.

\bibitem[Hu et~al.(2026)Hu, Xia, Liu, Liu, and Yang]{hu2026lota}
Hu, J., Xia, B., Liu, J., Liu, J., and Yang, W.
\newblock {LoTA-N2N}: Local trace adaptation for zero-shot self-supervised image denoising.
\newblock \emph{arXiv preprint arXiv:2607.24135}, 2026.
\newblock URL \url{https://arxiv.org/abs/2607.24135}.

\bibitem[Hui et~al.(2019)Hui, Gao, Yang, and Wang]{hui2019imdn}
Hui, Z., Gao, X., Yang, Y., and Wang, X.
\newblock Lightweight image super-resolution with information multi-distillation network.
\newblock In \emph{Proceedings of the 27th ACM International Conference on Multimedia}, pp.\  2024--2032, 2019.
\newblock \doi{10.1145/3343031.3351084}.

\bibitem[Irani \& Peleg(1991)Irani and Peleg]{irani1991}
Irani, M. and Peleg, S.
\newblock Improving resolution by image registration.
\newblock \emph{CVGIP: Graphical Models and Image Processing}, 53\penalty0 (3):\penalty0 231--239, 1991.
\newblock \doi{10.1016/1049-9652(91)90045-L}.

\bibitem[Jia et~al.(2022)Jia, Tang, Chen, Cardie, Belongie, Hariharan, and Lim]{vpt}
Jia, M., Tang, L., Chen, B.-C., Cardie, C., Belongie, S., Hariharan, B., and Lim, S.-N.
\newblock Visual prompt tuning.
\newblock \emph{arXiv preprint arXiv:2203.12119}, 2022.
\newblock URL \url{https://arxiv.org/abs/2203.12119}.

\bibitem[Jiang et~al.(2024)Jiang, Gao, Gao, Yang, Yi, Shi, Sun, and Wang]{jiangpfm}
Jiang, Q., Gao, S., Gao, Y., Yang, K., Yi, Z., Shi, H., Sun, L., and Wang, K.
\newblock Minimalist and high-quality panoramic imaging with {PSF}-aware transformers.
\newblock \emph{IEEE Transactions on Image Processing}, 33:\penalty0 4568--4583, 2024.
\newblock \doi{10.1109/TIP.2024.3441370}.

\bibitem[Jo et~al.(2018)Jo, Oh, Kang, and Kim]{duf}
Jo, Y., Oh, S.~W., Kang, J., and Kim, S.~J.
\newblock Deep video super-resolution network using dynamic upsampling filters without explicit motion compensation.
\newblock In \emph{Proceedings of the IEEE Conference on Computer Vision and Pattern Recognition}, pp.\  3224--3232, 2018.
\newblock URL \url{https://openaccess.thecvf.com/content_cvpr_2018/html/Jo_Deep_Video_Super-Resolution_CVPR_2018_paper.html}.

\bibitem[Kim et~al.(2016)Kim, Lee, and Lee]{vdsr}
Kim, J., Lee, J.~K., and Lee, K.~M.
\newblock Accurate image super-resolution using very deep convolutional networks.
\newblock In \emph{Proceedings of the IEEE Conference on Computer Vision and Pattern Recognition (CVPR)}, June 2016.

\bibitem[Kong et~al.(2022)Kong, Li, Liu, Liu, He, Bai, Chen, and Fu]{kong2022rlfn}
Kong, F., Li, M., Liu, S., Liu, D., He, J., Bai, Y., Chen, F., and Fu, L.
\newblock Residual local feature network for efficient super-resolution.
\newblock In \emph{IEEE/CVF Conference on Computer Vision and Pattern Recognition Workshops (CVPRW)}, 2022.
\newblock \doi{10.1109/CVPRW56347.2022.00092}.

\bibitem[Li et~al.(2024)Li, Sheng, Li, and Zhang]{omnissr}
Li, R., Sheng, X., Li, W., and Zhang, J.
\newblock {OmniSSR}: Zero-shot omnidirectional image super-resolution using stable diffusion model.
\newblock In \emph{European Conference on Computer Vision (ECCV)}, 2024.

\bibitem[Li et~al.(2022)Li, Barnes, Huang, and Zhang]{mpflow}
Li, Y., Barnes, C., Huang, K., and Zhang, F.-L.
\newblock Deep $360^\circ$ optical flow estimation based on multi-projection fusion.
\newblock In \emph{European Conference on Computer Vision (ECCV)}, pp.\  336--352, 2022.
\newblock \doi{10.1007/978-3-031-19833-5_20}.

\bibitem[Liang et~al.(2021)Liang, Cao, Sun, Zhang, Van~Gool, and Timofte]{swinir}
Liang, J., Cao, J., Sun, G., Zhang, K., Van~Gool, L., and Timofte, R.
\newblock Swinir: Image restoration using swin transformer.
\newblock In \emph{Proceedings of the IEEE/CVF International Conference on Computer Vision (ICCV) Workshops}, pp.\  1833--1844, October 2021.

\bibitem[Liang et~al.(2022{\natexlab{a}})Liang, Cao, Fan, Zhang, Ranjan, Li, Timofte, and {Van Gool}]{vrt}
Liang, J., Cao, J., Fan, Y., Zhang, K., Ranjan, R., Li, Y., Timofte, R., and {Van Gool}, L.
\newblock {VRT}: A video restoration transformer.
\newblock \emph{arXiv preprint arXiv:2201.12288}, 2022{\natexlab{a}}.
\newblock URL \url{https://arxiv.org/abs/2201.12288}.

\bibitem[Liang et~al.(2022{\natexlab{b}})Liang, Fan, Xiang, Ranjan, Ilg, Green, Cao, Zhang, Timofte, and {Van Gool}]{rvrt}
Liang, J., Fan, Y., Xiang, X., Ranjan, R., Ilg, E., Green, S., Cao, J., Zhang, K., Timofte, R., and {Van Gool}, L.
\newblock Recurrent video restoration transformer with guided deformable attention.
\newblock In \emph{Advances in Neural Information Processing Systems}, volume~35, 2022{\natexlab{b}}.
\newblock URL \url{https://papers.nips.cc/paper_files/paper/2022/hash/02687e7b22abc64e651be8da74ec610e-Abstract-Conference.html}.

\bibitem[Lim et~al.(2017)Lim, Son, Kim, Nah, and Lee]{edsr}
Lim, B., Son, S., Kim, H., Nah, S., and Lee, K.~M.
\newblock Enhanced deep residual networks for single image super-resolution.
\newblock In \emph{Proceedings of the IEEE Conference on Computer Vision and Pattern Recognition (CVPR) Workshops}, July 2017.

\bibitem[Liu et~al.(2021)Liu, Lin, Cao, Hu, Wei, Zhang, Lin, and Guo]{swin}
Liu, Z., Lin, Y., Cao, Y., Hu, H., Wei, Y., Zhang, Z., Lin, S., and Guo, B.
\newblock Swin transformer: Hierarchical vision transformer using shifted windows.
\newblock In \emph{Proceedings of the IEEE/CVF International Conference on Computer Vision (ICCV)}, pp.\  10012--10022, October 2021.

\bibitem[Loshchilov \& Hutter(2017)Loshchilov and Hutter]{adamw}
Loshchilov, I. and Hutter, F.
\newblock Decoupled weight decay regularization.
\newblock \emph{arXiv preprint arXiv:1711.05101}, 2017.
\newblock URL \url{https://arxiv.org/abs/1711.05101}.

\bibitem[Sajjadi et~al.(2018)Sajjadi, Vemulapalli, and Brown]{frvsr}
Sajjadi, M. S.~M., Vemulapalli, R., and Brown, M.
\newblock Frame-recurrent video super-resolution.
\newblock In \emph{Proceedings of the IEEE Conference on Computer Vision and Pattern Recognition}, pp.\  6626--6634, 2018.
\newblock URL \url{https://openaccess.thecvf.com/content_cvpr_2018/html/Sajjadi_Frame-Recurrent_Video_Super-Resolution_CVPR_2018_paper.html}.

\bibitem[Shi et~al.(2023)Shi, Shi, Hu, and Yang]{shiscene}
Shi, C., Shi, W., Hu, J., and Yang, W.
\newblock Semantic and gradient guided scene text image super-resolution.
\newblock In \emph{Image and Graphics (ICIG)}, pp.\  423--434, 2023.
\newblock \doi{10.1007/978-3-031-46308-2_35}.

\bibitem[Shi et~al.(2016)Shi, Caballero, Huszar, Totz, Aitken, Bishop, Rueckert, and Wang]{espcn}
Shi, W., Caballero, J., Huszar, F., Totz, J., Aitken, A.~P., Bishop, R., Rueckert, D., and Wang, Z.
\newblock Real-time single image and video super-resolution using an efficient sub-pixel convolutional neural network.
\newblock In \emph{Proceedings of the IEEE Conference on Computer Vision and Pattern Recognition (CVPR)}, June 2016.

\bibitem[Sullivan et~al.(2012)Sullivan, Ohm, Han, and Wiegand]{hevc}
Sullivan, G.~J., Ohm, J.-R., Han, W.-J., and Wiegand, T.
\newblock Overview of the high efficiency video coding ({HEVC}) standard.
\newblock \emph{IEEE Transactions on Circuits and Systems for Video Technology}, 22\penalty0 (12):\penalty0 1649--1668, 2012.
\newblock \doi{10.1109/TCSVT.2012.2221191}.

\bibitem[Sun et~al.(2018)Sun, Yang, Liu, and Kautz]{pwcnet}
Sun, D., Yang, X., Liu, M.-Y., and Kautz, J.
\newblock {PWC-Net}: {CNN}s for optical flow using pyramid, warping, and cost volume.
\newblock In \emph{Proceedings of the IEEE Conference on Computer Vision and Pattern Recognition}, pp.\  8934--8943, 2018.
\newblock URL \url{https://openaccess.thecvf.com/content_cvpr_2018/html/Sun_PWC-Net_CNNs_for_CVPR_2018_paper.html}.

\bibitem[Sun et~al.(2017)Sun, Lu, and Yu]{wspsnr}
Sun, Y., Lu, A., and Yu, L.
\newblock Weighted-to-spherically-uniform quality evaluation for omnidirectional video.
\newblock \emph{IEEE Signal Processing Letters}, 24\penalty0 (9):\penalty0 1408--1412, 2017.
\newblock \doi{10.1109/LSP.2017.2720693}.

\bibitem[Teed \& Deng(2020)Teed and Deng]{raft}
Teed, Z. and Deng, J.
\newblock {RAFT}: Recurrent all-pairs field transforms for optical flow.
\newblock In \emph{European Conference on Computer Vision}, 2020.
\newblock URL \url{https://arxiv.org/abs/2003.12039}.

\bibitem[Telili et~al.(2024)Telili, Farhat, Hamidouche, and Amirpour]{odvista}
Telili, A., Farhat, I., Hamidouche, W., and Amirpour, H.
\newblock {ODVista}: An omnidirectional video dataset for super-resolution and quality enhancement tasks.
\newblock \emph{arXiv preprint arXiv:2403.00604}, 2024.
\newblock URL \url{https://arxiv.org/abs/2403.00604}.

\bibitem[Telili et~al.(2025)Telili, Hamidouche, Farhat, Amirpour, Timmerer, et~al.]{odvista_challenge}
Telili, A., Hamidouche, W., Farhat, I., Amirpour, H., Timmerer, C., et~al.
\newblock 360-degree video super resolution and quality enhancement challenge: Methods and results.
\newblock \emph{arXiv preprint arXiv:2411.06738}, 2025.
\newblock URL \url{https://arxiv.org/abs/2411.06738}.
\newblock Version 2, revised July 2025; initially submitted November 2024.

\bibitem[Timofte et~al.(2017)Timofte, Agustsson, Van~Gool, Yang, and Zhang]{div2k}
Timofte, R., Agustsson, E., Van~Gool, L., Yang, M.-H., and Zhang, L.
\newblock Ntire 2017 challenge on single image super-resolution: Methods and results.
\newblock In \emph{Proceedings of the IEEE Conference on Computer Vision and Pattern Recognition (CVPR) Workshops}, July 2017.

\bibitem[Wang et~al.(2024)Wang, Cui, Li, Ren, and Cao]{bposr}
Wang, J., Cui, Y., Li, Y., Ren, W., and Cao, X.
\newblock Omnidirectional image super-resolution via bi-projection fusion.
\newblock In \emph{Proceedings of the AAAI Conference on Artificial Intelligence}, volume~38, pp.\  5454--5462, 2024.
\newblock \doi{10.1609/aaai.v38i6.28354}.

\bibitem[Wang et~al.(2019)Wang, Chan, Yu, Dong, and Loy]{edvr}
Wang, X., Chan, K. C.~K., Yu, K., Dong, C., and Loy, C.~C.
\newblock {EDVR}: Video restoration with enhanced deformable convolutional networks.
\newblock In \emph{Proceedings of the IEEE/CVF Conference on Computer Vision and Pattern Recognition Workshops}, 2019.
\newblock URL \url{https://openaccess.thecvf.com/content_CVPRW_2019/html/NTIRE/Wang_EDVR_Video_Restoration_With_Enhanced_Deformable_Convolutional_Networks_CVPRW_2019_paper.html}.

\bibitem[Wang et~al.(2004)Wang, Bovik, Sheikh, and Simoncelli]{ssim}
Wang, Z., Bovik, A.~C., Sheikh, H.~R., and Simoncelli, E.~P.
\newblock Image quality assessment: From error visibility to structural similarity.
\newblock \emph{IEEE Transactions on Image Processing}, 13\penalty0 (4):\penalty0 600--612, 2004.
\newblock \doi{10.1109/TIP.2003.819861}.

\bibitem[Xing et~al.(2019)Xing, Guan, Xu, Yang, Liu, and Wang]{mfqev2}
Xing, Q., Guan, Z., Xu, M., Yang, R., Liu, T., and Wang, Z.
\newblock {MFQE} 2.0: A new approach for multi-frame quality enhancement on compressed video.
\newblock \emph{arXiv preprint arXiv:1902.09707}, 2019.
\newblock URL \url{https://arxiv.org/abs/1902.09707}.
\newblock Author manuscript accepted to IEEE TPAMI.

\bibitem[Xu et~al.(2022)Xu, Zhang, Cai, Rezatofighi, and Tao]{gmflow}
Xu, H., Zhang, J., Cai, J., Rezatofighi, H., and Tao, D.
\newblock {GMFlow}: Learning optical flow via global matching.
\newblock In \emph{Proceedings of the IEEE/CVF Conference on Computer Vision and Pattern Recognition}, pp.\  8121--8130, 2022.
\newblock URL \url{https://openaccess.thecvf.com/content/CVPR2022/html/Xu_GMFlow_Learning_Optical_Flow_via_Global_Matching_CVPR_2022_paper.html}.

\bibitem[Yang et~al.(2018)Yang, Xu, Wang, and Li]{mfqe}
Yang, R., Xu, M., Wang, Z., and Li, T.
\newblock Multi-frame quality enhancement for compressed video.
\newblock In \emph{Proceedings of the IEEE Conference on Computer Vision and Pattern Recognition}, pp.\  6664--6673, 2018.
\newblock URL \url{https://openaccess.thecvf.com/content_cvpr_2018/html/Yang_Multi-Frame_Quality_Enhancement_CVPR_2018_paper.html}.

\bibitem[Yoon et~al.(2022)Yoon, Chung, Wang, and Yoon]{spheresr}
Yoon, Y., Chung, I., Wang, L., and Yoon, K.-J.
\newblock {SphereSR}: 360-degree image super-resolution with arbitrary projection via continuous spherical image representation.
\newblock In \emph{Proceedings of the IEEE/CVF Conference on Computer Vision and Pattern Recognition}, pp.\  5677--5686, 2022.
\newblock URL \url{https://openaccess.thecvf.com/content/CVPR2022/html/Yoon_SphereSR_360deg_Image_Super-Resolution_With_Arbitrary_Projection_via_Continuous_Spherical_CVPR_2022_paper.html}.

\bibitem[Yu et~al.(2023)Yu, Wang, Cao, Li, Shan, and Dong]{osrt}
Yu, F., Wang, X., Cao, M., Li, G., Shan, Y., and Dong, C.
\newblock {OSRT}: Omnidirectional image super-resolution with distortion-aware transformer.
\newblock In \emph{Proceedings of the IEEE/CVF Conference on Computer Vision and Pattern Recognition}, pp.\  13283--13292, 2023.
\newblock URL \url{https://openaccess.thecvf.com/content/CVPR2023/html/Yu_OSRT_Omnidirectional_Image_Super-Resolution_With_Distortion-Aware_Transformer_CVPR_2023_paper.html}.

\bibitem[Yuan \& Richardt(2021)Yuan and Richardt]{flow360}
Yuan, M. and Richardt, C.
\newblock $360^\circ$ optical flow using tangent images.
\newblock In \emph{British Machine Vision Conference (BMVC)}, 2021.

\bibitem[Zeng et~al.(2025)Zeng, Li, and Xiong]{pnpvcve}
Zeng, H., Li, J., and Xiong, Z.
\newblock Plug-and-play versatile compressed video enhancement.
\newblock In \emph{Proceedings of the IEEE/CVF Conference on Computer Vision and Pattern Recognition}, pp.\  17767--17777, 2025.
\newblock URL \url{https://arxiv.org/abs/2504.15380}.

\bibitem[Zhang et~al.(2018{\natexlab{a}})Zhang, Isola, Efros, Shechtman, and Wang]{lpips}
Zhang, R., Isola, P., Efros, A.~A., Shechtman, E., and Wang, O.
\newblock The unreasonable effectiveness of deep features as a perceptual metric.
\newblock In \emph{Proceedings of the IEEE/CVF Conference on Computer Vision and Pattern Recognition}, pp.\  586--595, 2018{\natexlab{a}}.
\newblock URL \url{https://openaccess.thecvf.com/content_cvpr_2018/html/Zhang_The_Unreasonable_Effectiveness_CVPR_2018_paper.html}.

\bibitem[Zhang et~al.(2018{\natexlab{b}})Zhang, Li, Li, Wang, Zhong, and Fu]{rcan}
Zhang, Y., Li, K., Li, K., Wang, L., Zhong, B., and Fu, Y.
\newblock Image super-resolution using very deep residual channel attention networks.
\newblock In \emph{Proceedings of the European Conference on Computer Vision (ECCV)}, September 2018{\natexlab{b}}.

\bibitem[Zhang et~al.(2018{\natexlab{c}})Zhang, Tian, Kong, Zhong, and Fu]{rdn}
Zhang, Y., Tian, Y., Kong, Y., Zhong, B., and Fu, Y.
\newblock Residual dense network for image super-resolution.
\newblock In \emph{Proceedings of the IEEE Conference on Computer Vision and Pattern Recognition (CVPR)}, June 2018{\natexlab{c}}.

\bibitem[Zhao et~al.(2021)Zhao, Xu, and Zhou]{rfda}
Zhao, M., Xu, Y., and Zhou, S.
\newblock Recursive fusion and deformable spatiotemporal attention for video compression artifact reduction.
\newblock In \emph{Proceedings of the 29th ACM International Conference on Multimedia}, pp.\  5646--5654, 2021.
\newblock \doi{10.1145/3474085.3475710}.
\newblock URL \url{https://arxiv.org/abs/2108.02110}.

\bibitem[Zhou et~al.(2023)Zhou, Li, Guo, Bai, Cheng, and Hou]{srformer}
Zhou, Y., Li, Z., Guo, C.-L., Bai, S., Cheng, M.-M., and Hou, Q.
\newblock Srformer: Permuted self-attention for single image super-resolution.
\newblock In \emph{Proceedings of the IEEE/CVF International Conference on Computer Vision (ICCV)}, pp.\  12780--12791, October 2023.

\bibitem[Zhu et~al.(2024)Zhu, Hao, Ding, Liu, Mo, Sun, Zhou, and Zhu]{cpga}
Zhu, Q., Hao, J., Ding, Y., Liu, Y., Mo, Q., Sun, M., Zhou, C., and Zhu, S.
\newblock {CPGA}: Coding priors-guided aggregation network for compressed video quality enhancement.
\newblock In \emph{Proceedings of the IEEE/CVF Conference on Computer Vision and Pattern Recognition}, pp.\  2964--2974, 2024.
\newblock URL \url{https://openaccess.thecvf.com/content/CVPR2024/html/Zhu_CPGA_Coding_Priors-Guided_Aggregation_Network_for_Compressed_Video_Quality_Enhancement_CVPR_2024_paper.html}.

\bibitem[Zhu et~al.(2019)Zhu, Hu, Lin, and Dai]{dcnv2}
Zhu, X., Hu, H., Lin, S., and Dai, J.
\newblock Deformable convnets v2: More deformable, better results.
\newblock In \emph{Proceedings of the IEEE/CVF Conference on Computer Vision and Pattern Recognition (CVPR)}, June 2019.

\end{thebibliography}

\clearpage
\onecolumn
\appendix
\setlength{\abovedisplayskip}{5pt plus 1pt minus 2pt}
\setlength{\belowdisplayskip}{5pt plus 1pt minus 2pt}
\setlength{\parskip}{3pt plus 0.5pt minus 1.5pt}
\setlength{\intextsep}{8pt plus 2pt minus 2pt}
\begin{center}
{\Large\bfseries Supplementary material}
\end{center}

\section{Runtime, seam error and temporal consistency}
\label{app:runtime}
\paragraph{Runtime per triplet.}
At $\times4$, QP42, the median time rises from 240.2~ms for frozen SwinIR to 264.9~ms for Full (Table~\ref{tab:timing}). The difference between these medians is 24.7~ms (10.3\%). Full takes 6.5~ms longer than ERP. The head accounts for 7.4~ms of the Full pipeline. Section~\ref{app:arch} measures one and two passes with features already on the GPU.

\begin{table}[H]
\centering
\caption{\textbf{SwinIR at QP42.} Left, median milliseconds per $\times4$ triplet including RGB return, with added trainable parameters in millions (M). Right, seam MSE reduction and change in temporal error relative to frozen SwinIR. Each pair gives Center / Full. Larger reductions and more negative changes indicate lower error.}
\label{tab:timing}
\begingroup\small\setlength{\tabcolsep}{1pt}
\begin{tabular*}{.43\linewidth}{@{\extracolsep{\fill}}lrrr@{}}
\toprule
Pipeline & M & Total & Head\\
\midrule
SwinIR & 0 & 240.2 & --\\
+ Center only & 0.149 & 249.2 & 6.8\\
+ ERP only & 0.149 & 258.4 & 7.3\\
+ Full & 0.149 & 264.9 & 7.4\\
\bottomrule
\end{tabular*}\hfill
\begin{tabular*}{.53\linewidth}{@{\extracolsep{\fill}}ccrr@{}}
\toprule
Set & Scale & Seam reduction & $10^3\Delta E_T$\\
\midrule
A & $\times2$ & 6.75\% / 8.07\% & $-1.199/-1.754$\\
A & $\times4$ & 6.35\% / 7.37\% & $-1.204/-1.636$\\
B & $\times2$ & 7.11\% / 7.33\% & $-0.570/-0.660$\\
B & $\times4$ & 6.18\% / 6.35\% & $-0.510/-0.528$\\
\bottomrule
\end{tabular*}
\endgroup
\end{table}

\paragraph{Seam and temporal errors.}
We pool area-weighted luminance errors over the outermost 32 columns on each side of the seam. Let $e_t$ be the prediction error in luminance. We evaluate the temporal residual $E_T=\operatorname{mean}_{w,M^+}|e_t-\mathcal W_{t\rightarrow t+1}(e_{t+1})|$ using the periodic warp and forward support on 93 consecutive pairs per A clip and three per B clip. Motion errors near occlusions can affect this measure.
Full reduces seam MSE and temporal error more than Center on both datasets at both scales. The difference in seam reduction at $\times4$ is 1.02 percentage points on A and 0.17 on B.

\paragraph{Adaptation budget.}
In Table~\ref{tab:controls}, fine-tuning updates all weights except fixed color shifts at an initial learning rate of $2\times10^{-5}$. Expansion inserts residual bottlenecks after frozen features at $4.5\times10^{-4}$, matching the head size within 1\%. Both use the reconstruction loss and the same crops, updates, moving averages, validation schedule and blend.

\section{Unaligned RGB and substitution of the source prediction}
\label{app:projection-pairs}
All comparisons use the video windows of Table~\ref{tab:transfer} at $\times4$, QP42. For each video model, we hold its frozen prediction $B_t$ fixed in the RGB update (Eq.~\ref{eq:blend}). We refit Center, ERP and Full for each video model using the SwinIR training clips, 2,100 updates and the same validation rule. The controls below change the information available to the correction network.

\paragraph{Unaligned RGB.}
We replace the motion features with nine decoded RGB channels in $[-1,1]$, keep the 18 spatial channels, remove the mask and widen the trunk from 48 to 49 channels. This gives 148,976 parameters versus 148,960 for Full. Full gains 0.0291--0.0298~dB on A and 0.0138--0.0152~dB on B over this control. The comparison tests alignment and masking together.

\paragraph{Source residual (Copy).}
For the transferred ERP head, we replace only $R_t$ with the packed residual from SwinIR. Using the target model's own residual improves WS by 0.0172--0.0982~dB over Copy across the eight comparisons. Section~\ref{app:target} tests whether this advantage persists when the alternative input is also used during training.

\begin{table}[H]
\centering
\caption{\textbf{Transfer controls at $\times4$, QP42.} RGB and Copy give WS-PSNR gains (dB) over the frozen video model. Differences use the transferred Center, ERP and Full heads in Table~\ref{tab:transfer}. A and B denote ODVista20 and OpenSAL100.}
\label{tab:rgb}
\begingroup\small\setlength{\tabcolsep}{0.8pt}
\begin{tabular*}{\linewidth}{@{\extracolsep{\fill}}llrrrrrr@{}}
\toprule
Set & Backbone & RGB & Full $-$ RGB & Copy & ERP $-$ Copy & ERP $-$ Center & Full $-$ ERP\\
\midrule
\multirow{4}{*}{A} & BasicVSR & 0.2264 & +0.0295 & 0.2185 & +0.0223 & +0.0276 & +0.0151\\
 & STDAN & 0.2308 & +0.0291 & 0.2180 & +0.0266 & +0.0269 & +0.0153\\
 & BasicVSR++ & 0.2175 & +0.0298 & 0.2148 & +0.0172 & +0.0280 & +0.0153\\
 & EDVR-M & 0.2169 & +0.0295 & 0.1912 & +0.0410 & +0.0297 & +0.0142\\
\midrule
\multirow{4}{*}{B} & BasicVSR & 0.2360 & +0.0138 & 0.1911 & +0.0460 & $-0.0022$ & +0.0127\\
 & STDAN & 0.2449 & +0.0138 & 0.1901 & +0.0548 & $-0.0036$ & +0.0138\\
 & BasicVSR++ & 0.2222 & +0.0152 & 0.1882 & +0.0363 & $-0.0017$ & +0.0129\\
 & EDVR-M & 0.2055 & +0.0150 & 0.1096 & +0.0982 & +0.0022 & +0.0127\\
\bottomrule
\end{tabular*}
\endgroup
\end{table}

\clearpage
\section{What information transfers across predictors?}
\label{app:target}
\paragraph{Retraining the controls.}
Copy changes the input at test time. For a control trained on its own input, we train two additional ERP heads on the SwinIR task. Zero sets $R_t$ to zero. Decoded computes $R_t$ from a bicubic upsampling of the decoded center, keeping all 16 channels active. We transfer each head to the same frozen video models. All variants add their correction to the target RGB prediction. Only Target reads that prediction before computing the correction.

\begin{table}[H]
\centering
\caption{\textbf{Access to the target prediction at $\times4$, QP42.} WS-PSNR gains over each video model and paired differences in dB. Target is the transferred ERP head in Table~\ref{tab:transfer}. The last column counts clips where Target improves on Decoded.}
\label{tab:target}
\small\setlength{\tabcolsep}{2pt}
\begin{tabular*}{.98\linewidth}{@{\extracolsep{\fill}}llrrrrr@{}}
\toprule
Set & Transferred to & Zero & Decoded & Target & Target $-$ Decoded [95\% interval] & Clips ahead\\
\midrule
A & BasicVSR   & 0.1794 & 0.2026 & 0.2408 & $0.0382\,[0.0330,0.0433]$ & 20/20\\
  & STDAN      & 0.1765 & 0.1993 & 0.2446 & $0.0453\,[0.0379,0.0526]$ & 20/20\\
  & BasicVSR++ & 0.1792 & 0.2022 & 0.2320 & $0.0298\,[0.0246,0.0350]$ & 20/20\\
  & EDVR-M     & 0.1716 & 0.1944 & 0.2322 & $0.0378\,[0.0318,0.0435]$ & 20/20\\
\midrule
B & BasicVSR   & 0.1333 & 0.1611 & 0.2371 & $0.0760\,[0.0694,0.0825]$ & 99/100\\
  & STDAN      & 0.1273 & 0.1540 & 0.2449 & $0.0909\,[0.0842,0.0977]$ & 100/100\\
  & BasicVSR++ & 0.1313 & 0.1585 & 0.2245 & $0.0660\,[0.0610,0.0711]$ & 99/100\\
  & EDVR-M     & 0.1149 & 0.1416 & 0.2078 & $0.0662\,[0.0612,0.0713]$ & 99/100\\
\bottomrule
\end{tabular*}
\end{table}

Target gains 0.0298--0.0453~dB on A and 0.0660--0.0909~dB on B over Decoded. All eight paired intervals exclude zero. Target leads on 80/80 clip--model pairs on A and 397/400 on B. These counts reuse each clip across four models.

\paragraph{Changing both the predictor and the resolution.}
We transfer the $1024\times512$ SwinIR ERP head to BasicVSR++ on three-frame windows at $2048\times1024$. We resize 48 source frames with Lanczos, downsample by four and encode with x265 (medium, QP42, 30 fps, key interval 32). Both sets use centers 8, 9, 24, 25, 40 and 41. We refit at the higher resolution with the same nine training and three validation clips, training centers, crop size and 2,100 updates.

\begin{table}[H]
\centering
\caption{\textbf{Transfer to BasicVSR++ at $2048\times1024$.} Frozen WS-PSNR and mean gains (dB) over three independent runs. Retained is the ratio of the mean spherical MSE reductions for transfer and refitting. Intervals resample whole clips.}
\label{tab:joint}
\small\setlength{\tabcolsep}{2pt}
\begin{tabular*}{.98\linewidth}{@{\extracolsep{\fill}}lrrrrr@{}}
\toprule
Set & Frozen WS & Transfer & Refit & Transfer $-$ refit [95\% interval] & Retained [95\% interval]\\
\midrule
A & 23.1824 & 0.2085 & 0.2228 & $-0.0143\,[-0.0230,-0.0075]$ & $93.7\%\,[91.2,96.3]$\\
B & 24.5109 & 0.2199 & 0.2365 & $-0.0166\,[-0.0222,-0.0115]$ & $93.2\%\,[91.1,95.2]$\\
\bottomrule
\end{tabular*}
\end{table}

Refitting gives higher WS on both sets. The lower-resolution source head retains 93.7\% and 93.2\% of the refitted head's spherical MSE reduction on A and B, respectively.

\section{Do interior samples improve coverage at fixed endpoints?}
\label{app:known}
We render four panoramas from Fig.~\ref{fig:qualitative} at identity and at $\pm3^\circ$ about each Cartesian axis. Averaging $4\times4$ subpixels gives $256\times128$ luminance images without occlusions or coding. At 1,728 rays per pair we match $5\times5$ patches on a $7\times7$ integer grid. ERP wraps horizontally and tangent patches map offsets to the sphere.

For a ray $v$ rotated by $R$, the nearest candidate $u_i$ has error $d=(256/\pi)\min_i\arcsin(\lVert u_i-Rv\rVert_2/2)$ in equatorial pixels. We average $d$ and the hit indicator $\mathbf{1}[d\leq 0.5]$ with cosine latitude weights, then average over 24 pairs. Holding both ERP and tangent matches fixed, adding the $3/8$ and $5/8$ samples lowers mean error from 0.4511 to 0.4377 and raises half-pixel coverage from 76.85\% to 78.01\%. This test measures coverage under rotation. Table~\ref{tab:features} compares sampling rules on compressed video.

\clearpage
\section{Separating residual inputs, training and sign reversal}
\label{app:arch}
\paragraph{Input and training controls.}
We compare the packed residual $R_t$ with the concatenation of $8(\mathcal P_4Y(B_t)-0.5)$ and $8(L_t-0.5)$. The ERP head repeats each endpoint, so the concatenated variant stores the decoded center in a redundant endpoint-difference channel. All variants have 148,960 parameters and use the same crops, flow, masks, blend and 2,100 updates. We train each on SwinIR for transfer and on BasicVSR++ for refitting. Plain minimizes $\mathcal L_{\rm rec}$ on $r^+$ alone. Paired trains on both signs with the consistency penalty. We evaluate each checkpoint with one pass ($r^+$) and two passes ($(r^++r^-)/2$).

\begin{table}[H]
\centering
\caption{\textbf{SwinIR to BasicVSR++ at $\times4$, QP42.} Transfer and Refit give WS-PSNR gains (dB) over frozen BasicVSR++. Retained compares spherical MSE reductions. Gap is the transfer gain in the highlighted row minus the gain in each row.}
\label{tab:signed}
\footnotesize
\setlength{\tabcolsep}{3pt}
\begin{tabular*}{\linewidth}{@{\extracolsep{\fill}}llcrrrrrrrr@{}}
\toprule
& & & \multicolumn{4}{c}{ODVista20} & \multicolumn{4}{c}{OpenSAL100}\\
\cmidrule(lr){4-7}\cmidrule(lr){8-11}
Input & Training & Passes & Transfer & Refit & Retained & Gap & Transfer & Refit & Retained & Gap\\
\midrule
Concatenated & Plain  & 1 & 0.2063 & 0.2081 & 99.2\% & +0.0257 & 0.1818 & 0.1835 & 99.1\% & +0.0427\\
Concatenated & Plain  & 2 & 0.2145 & 0.2166 & 99.1\% & +0.0175 & 0.2004 & 0.2027 & 98.9\% & +0.0241\\
Concatenated & Paired & 1 & 0.2063 & 0.2089 & 98.8\% & +0.0257 & 0.1871 & 0.1912 & 97.9\% & +0.0374\\
Concatenated & Paired & 2 & 0.2251 & 0.2269 & 99.2\% & +0.0069 & 0.2149 & 0.2176 & 98.8\% & +0.0096\\
\midrule
$R_t$ & Plain  & 1 & 0.2130 & 0.2130 & 100.0\% & +0.0190 & 0.1950 & 0.1952 & 99.9\% & +0.0295\\
$R_t$ & Plain  & 2 & 0.2258 & 0.2262 & 99.8\%  & +0.0062 & 0.2161 & 0.2179 & 99.2\% & +0.0084\\
$R_t$ & Paired & 1 & 0.2132 & 0.2137 & 99.8\%  & +0.0188 & 0.1966 & 0.1959 & 100.3\% & +0.0279\\
\dcrrow
$R_t$ & Paired & 2 & 0.2320 & 0.2333 & 99.5\% & --- & 0.2245 & 0.2252 & 99.7\% & ---\\
\bottomrule
\end{tabular*}
\end{table}

\paragraph{What changes at two passes?}
With paired training and two passes fixed, replacing concatenation with $R_t$ adds 0.0069~dB on A and 0.0096~dB on B (Table~\ref{tab:signed}). With $R_t$ and two passes fixed, paired training adds 0.0062 and 0.0084~dB over plain training. This comparison measures the joint effect of training on both signs and using the consistency penalty.

\paragraph{Sign reversal versus horizontal flipping.}
We use the same paired weights to compare sign reversal with horizontal flipping. Both methods average two predictions before clipping. For the flip, we permute the packed subpixels and reverse the output flip before averaging. The training comparison keeps $R_t$ and two-pass sign reversal fixed and changes only the training objective.

\begin{table}[H]
\centering
\caption{\textbf{Two-pass controls across four video models.} Mean WS-PSNR differences (dB) over the four models in Table~\ref{tab:transfer} and three runs. Sign compares sign reversal with a horizontal flip. Training compares paired with plain training. Wins count clip--model pairs where sign reversal gives lower mean spherical MSE than flipping.}
\label{tab:equaltime}
\small
\begin{tabular*}{.9\linewidth}{@{\extracolsep{\fill}}crrrrrr@{}}
\toprule
& \multicolumn{3}{c}{ODVista20} & \multicolumn{3}{c}{OpenSAL100}\\
\cmidrule(lr){2-4}\cmidrule(l){5-7}
QP & Wins & Sign & Training & Wins & Sign & Training\\
\midrule
32 & 80/80 & +0.0131 & +0.0091 & 397/400 & +0.0180 & +0.0094\\
37 & 80/80 & +0.0109 & +0.0106 & 400/400 & +0.0151 & +0.0125\\
42 & 80/80 & +0.0077 & +0.0072 & 400/400 & +0.0115 & +0.0097\\
\bottomrule
\end{tabular*}
\end{table}

Sign reversal improves WS by 0.0077--0.0180~dB over flipping across the six dataset--QP combinations. It wins 1,437 of 1,440 clip--model--QP comparisons. The three exceptions occur on B at QP32. Each clip contributes to multiple comparisons.

\paragraph{Cost of the second pass.}
With features already on a shared RTX~4090, one and two passes take 2.76 and 5.51~ms, respectively. We report medians over 20 alternating rounds on nine $1024\times512$ validation frames, using CUDA events after warm-up. These measurements isolate network execution. Table~\ref{tab:timing} reports complete pipeline timings, including RGB return.

\end{document}